\pdfoutput=1
\documentclass{article}

\usepackage{placeins}
\usepackage[utf8]{inputenc}
\usepackage[T1]{fontenc}
\usepackage[round,authoryear]{natbib}
\usepackage{cleantemplate}
\usepackage{url}
\usepackage{microtype}
\usepackage{charter}
\usepackage[scaled=0.92]{helvet}

\usepackage{amsmath,amssymb}
\usepackage{graphicx}
\usepackage{booktabs}
\usepackage{tabularx}
\usepackage{array}
\usepackage{multirow}
\usepackage[font=small,labelfont=bf,hypcap=true]{caption}
\usepackage{enumitem}
\ifdefined\pdfsuppressptexinfo \pdfsuppressptexinfo=-1 \fi

\makeatletter
\renewcommand{\@maketitle}{%
  \vbox{%
    \hsize\textwidth
    \linewidth\hsize
    \vskip 0.1in
    {\raggedright\fontsize{17}{20}\selectfont\bfseries\hyphenpenalty=10000\exhyphenpenalty=10000 Causal inference for ship speed--fuel elasticity: Engine rpm as an instrumental variable and counterfactual audit of fuel models\par}
    \vskip 0.2in
    {\raggedright\normalsize\textbf{Jihwan~Lee\,$^{1*}$, Donghyun~Kim\,$^{2}$, Heungjun~Im\,$^{1}$, Seongphil~Kang\,$^{3}$}\par}
    \vskip 0.1in
    {\small
    $^{1}$\,Department of Industrial and Data Engineering, Major in Industrial Data Science and Engineering, Pukyong National University, Busan, 48513, Republic of Korea\\
    $^{2}$\,Department of AX Sustainability Convergence, Pukyong National University, Busan, 48513, Republic of Korea\\
    $^{3}$\,LAB021 Co., Ltd., Busan, Republic of Korea\par}
    \vskip 0.35in
  }%
  \begingroup
    \renewcommand{\thefootnote}{}%
    \renewcommand{\@makefnmark}{}%
    \footnotetext{$^{*}$\,Correspondence: \texttt{jihwan@pknu.ac.kr}}%
  \endgroup
}
\makeatother

\title{Causal inference for ship speed--fuel elasticity: Engine rpm as an instrumental variable and counterfactual audit of fuel models}
\author{}

\begin{document}

\maketitle

\begin{abstract}
Maritime decarbonization policy and voyage speed optimization depend on a causal quantity, namely how much fuel a deliberate slowdown saves. Yet direct regressions on operational logs yield elasticities far below the cubic law, while machine learning (ML) fuel models are routinely deployed in speed optimizers based on predictive accuracy alone. Both failures share one physical root cause. Recorded sailing speed mixes deliberate crew orders with unobserved sea and hull resistance and speed measurement errors. To separate causal intervention from observational association, we develop a causal inference framework combining a physical causal graph, main-engine rpm as an instrumental variable (IV), and discrete open-sea speed-change events across 4.46 million 10-minute sensor records from 21 fixed-pitch-propeller vessels. Isolating intentional speed changes recovers a causal speed--fuel elasticity of 2.56 (2.74 in discrete events), nearly double the 1.34 direct-regression slope, consistently across vessels, water-referenced sensors, shaft power, and noon reports. Bias decomposition attributes 73\% of direct-regression downward bias to unobserved resistance and 27\% to speed errors, and simulations show that weather selection alone can produce low-speed flattening. Auditing five ML fuel models exposes the same bias. Speed-only ensembles imply slowdown elasticities of 0.89--0.95, whereas adding engine rpm lifts $R^2$ to 0.970 yet flips fixed-rpm speed queries to $-0.065$. Coupling speed queries with the implied engine-rpm shift raises this to 2.09 (2.49 within the observed range). Overall, our results reaffirm slow steaming as an effective decarbonization lever (15.2\% main-engine saving per mile for a 10\% slowdown) and establish counterfactual auditing for data-driven voyage optimizers.
\end{abstract}


\section{Introduction}
\label{sec:intro}

Operational voyage optimization and maritime climate policy depend on a single causal quantity, namely how much main-engine fuel consumption changes when an operator deliberately lowers sailing speed. Because total shipping (international, domestic, and fishing) accounted for nearly 2.9\% of global anthropogenic greenhouse gas emissions in 2018 and zero-carbon fuels require decades to scale \citep{imo2020fourth}, near-term decarbonization relies heavily on slow steaming, voyage speed optimization, and market-based carbon pricing such as bunker levies and emissions trading schemes \citep{corbett2009effectiveness, lagouvardou2022impacts}. Under idealized calm-water naval architecture, propulsion power scales roughly with the cube of speed ($F \propto V^3$), so cutting speed by 10\% lowers main-engine fuel burn per nautical mile by nearly 19\%. Over the past decade, however, empirical regressions on operational logs and high-accuracy machine learning (ML) fuel models have produced sharply conflicting answers. Operational estimates at low sailing speeds imply elasticities near or below 1.0 \citep{adland2020optimal, berthelsen2021prediction}, where slowing down appears to save almost no fuel per mile or even increase it, casting doubt on slow steaming and risking speed optimizers that push vessels in the wrong direction.

This contradiction appears across two major research streams in maritime transportation. In empirical shipping economics, direct regressions of daily fuel consumption on observed sailing speed in tanker noon reports yield overall elasticities of only 1.87 for Aframax and 1.98 for Suezmax tankers, with slopes in the lowest speed band falling to 0.11 and 0.76, respectively \citep{adland2020optimal}, while regressions of propulsion power on speed across 88 tankers report laden speed--power exponents as low as 0.23--0.63 below design speed \citep{berthelsen2021prediction}. Such flat slopes imply only a fraction of the fuel abatement expected from slow steaming and have been cited to question the effectiveness of carbon levies. In operational analytics, ML fuel consumption (FOC) models trained on noon reports and onboard sensor streams are increasingly plugged directly into voyage speed optimizers. Some architectures omit engine controls altogether and treat recorded speed as the decision input \citep{du2019twophase, yan2020development, luo2023comparison}, whereas others combine vessel speed with engine rotational speed (rpm) or shaft power \citep{besikci2016artificial}, pushing predictive $R^2$ to 0.97 and above \citep{gkerekos2019machine, karagiannidis2021datadriven}. Yet even carefully engineered pre-departure models on continuous sensor logs show a partial dependence on speed that is gentler than the cubic law \citep{im2026comparative}, raising a fundamental question about whether high predictive accuracy translates into reliable speed decisions.

In this study, we argue that both failures stem from the same physical and statistical root cause. In real maritime operations, observed sailing speed is not an exogenous decision variable chosen in isolation. It is an endogenous outcome jointly determined by the crew's engine setting, unobserved sea and hull resistance, and speed measurement error. Heavy seas and progressive hull fouling slow a vessel down while raising fuel burn per mile, creating a negative correlation between speed and fuel whenever engine settings stay fixed \citep{adland2018energy, psaraftis2023ship}. Direct regressions and speed-only ML models mix these involuntary slowdowns with deliberate operator speed cuts, pulling the estimated elasticity downward. Models combining speed and engine rpm face an even sharper failure, because holding rpm fixed isolates only the resistance channel and can flip the predicted slowdown response to the wrong sign.

Standard empirical approaches cannot resolve this endogeneity problem. Large-scale randomized speed trials across commercial fleets are impractical under charter schedules and safety constraints. Simply adding more weather or draft covariates to regression or ML models also falls short, because hull fouling, local current shear, and real-time wave resistance remain unobserved in operational logs, a limitation noted even in the first single-vessel causal study of ship fuel consumption \citep{cao2026data}. As methodological work across econometrics, causal inference, and maritime analytics warns, high predictive accuracy on observational logs does not identify the causal effect of an operational intervention \citep{athey2017beyond, mullainathan2017machine, hernan2019second, yan2021data}.

To address this challenge, we introduce a causal inference framework grounded in ship propulsion physics. On fixed-pitch-propeller vessels, crews do not control sailing speed directly. They set main-engine rpm, which simultaneously drives vessel speed and main-engine fuel flow, whereas unobserved sea resistance, hull fouling, and speed-sensor errors disturb recorded speed without changing the crew's engine order. Formalizing this propulsion structure in a causal graph (DAG) allows us to isolate intentional speed changes using engine rpm as an instrumental variable (IV) and cross-check our panel estimates against discrete open-sea engine-order changes. Applying this framework to 4.46 million 10-minute onboard sensor records from 21 vessels over 55 months, we answer two linked questions. What is the true causal speed--fuel elasticity when an operator intentionally changes vessel speed, and how much of the downward bias in direct regressions comes from unobserved resistance versus speed measurement error? And do representative ML fuel models recover physically valid fuel savings when queried for deliberate speed reductions, and how should operational fuel models be audited and structured for speed decisions?

This study makes three main contributions to maritime transportation research and operational analytics.

\begin{itemize}
  \item \textbf{Multi-vessel causal identification of the speed--fuel elasticity.} Using engine rpm as an IV alongside discrete open-sea speed-change events, we recover a fleet-wide causal elasticity of 2.56 (2.74 in discrete engine-order events), nearly double the 1.34 slope from direct speed regression. This estimate holds across individual vessels, water-referenced speed sensors, shaft-power torque meters, manual noon reports, and nonlinear DML-IV, supporting the empirical case for slow steaming and carbon pricing. It also differs between ballast and laden voyages.
  \item \textbf{Unified explanation and decomposition of observational bias.} We derive and empirically test a closed-form bias decomposition showing that direct speed regression is a sample-dependent mixture of intentional speed changes and unobserved disturbances. Dual-sensor analysis attributes 73\% of the downward bias to unobserved hull and sea resistance and 27\% to speed measurement error, explaining why prior regressions conflict across averaging horizons. Simulations further show that weather selection alone can produce an apparent low-speed flattening.
  \item \textbf{Counterfactual auditing and design principles for data-driven fuel models.} Auditing five representative ML fuel architectures against our causal benchmark and historical engine-order events shows that predictive fit fails to guard against directional decision errors. Speed-only tree ensembles compress the implied elasticity to 0.89--0.95 (predicting almost no per-mile fuel saving under a 10\% slowdown), while a joint speed-and-rpm model reaches high predictive accuracy yet flips single-variable speed queries to $-0.065$. Coupling speed changes with the physically implied engine-rpm shift raises the implied elasticity to 2.09 across all windows and 2.49 within each vessel's observed range, which motivates concrete counterfactual audit tests and rpm-anchored design principles for future voyage-optimization systems.
\end{itemize}

The remainder of this paper is organized as follows. Section~\ref{sec:lit} reviews the speed--fuel elasticity debate, data-driven FOC modeling, and the distinction between prediction and causal intervention. Section~\ref{sec:data} describes the 21-vessel operational dataset, cleaning rules, and empirical motivation. Section~\ref{sec:method} presents the causal DAG, bias decomposition, IV estimation and validity checks, and ML audit design. Section~\ref{sec:results} reports our empirical elasticity estimates, robustness checks, bias decomposition, ML counterfactual audit, and operating-state heterogeneity. Section~\ref{sec:discussion} discusses prior empirical conflicts, practical model design, policy implications, and limitations, and Section~\ref{sec:conclusion} concludes.

\section{Literature Review}
\label{sec:lit}

This study sits at the intersection of three research streams: empirical debates over the ship speed--fuel elasticity, data-driven fuel consumption modeling for operational optimization, and the growing methodological divide between observational prediction and causal intervention. Below, we review each stream and identify the three specific gaps addressed in this paper.

\subsection{Empirical speed--fuel elasticity and the cubic-law debate}
\label{sec:lit_elasticity}

The relationship between vessel sailing speed and main-engine fuel consumption underpins maritime operational planning and decarbonization policy. Under idealized calm-water naval architecture, propulsion power scales approximately with the cube of speed ($F \propto V^3$), so cutting speed by 10\% lowers main-engine fuel use per unit distance by nearly 19\%. Classical maritime speed-optimization models build on this cubic benchmark to analyze speed choice under fluctuating bunker prices and freight rates \citep{ronen1982effect}. In a survey of over 40 speed models, \citet{psaraftis2013speed} confirm that most maritime optimization models rely on this cubic benchmark. In a subsequent modeling study, \citet{psaraftis2014ship} extend this benchmark to joint speed--routing optimization incorporating cargo weight.

Decarbonization policy evaluations have likewise relied on the cubic law, either directly or with engineering adjustments. Assuming an exact calm-water cubic law, \citet{corbett2009effectiveness} estimate that a USD 150/t fuel tax induces 20\%--30\% speed-related CO$_2$ reductions across US-calling containerships. Accounting for rising specific fuel oil consumption (SFOC) during deep slow steaming, \citet{cariou2011slow} estimates a USD 350--400/t bunker break-even price to sustain container-ship slow steaming. Adding sea-state wave resistance and speed-dependent propulsion efficiency to a calm-water cubic base, \citet{lindstad2011reductions} still find 19\%--28\% fleet-wide CO$_2$ abatement at negative or zero cost. In empirical calibration for liner networks, \citet{wang2012sailing} fit power functions across five voyage legs spanning three container-ship sizes (3,000--8,000 TEU) and report exponents between 2.71 and 3.31. At the global regulatory level, the Fourth IMO GHG Study retains a speed exponent of 3 and a draft exponent of 0.66 alongside fixed weather and fouling modifiers \citep{imo2020fourth}. Recent market-based assessments further show that tanker bunker-levy CO$_2$ cuts (1\%--43\%) depend heavily on speed--fuel responsiveness across freight regimes \citep{lagouvardou2022impacts}, while analytical studies warn that ill-designed operational intensity metrics such as the Carbon Intensity Indicator (CII) can create perverse compliance incentives even at fixed speed \citep{wang2021paradox}. Across operational optimization, decarbonization policy, and global emissions inventories, a steep near-cubic speed--fuel elasticity has thus served as the standard premise behind slow steaming and bunker-pricing policies.

Over the past decade, however, econometric studies regressing recorded fuel consumption directly on observed sailing speed have challenged this cubic benchmark. Analyzing 418 noon reports from a pure car and truck carrier, \citet{bialystocki2016estimation} apply sequential draft and weather normalizations and fit a quadratic fuel--speed polynomial ($R^2 = 0.8829$) flatter than a cubic curve. Using 11,925 daily noon reports across 16 sister oil tankers, \citet{adland2020optimal} estimate fixed log--log elasticities of only 1.871 for Aframax tankers and 1.978 for Suezmax tankers, and further find in piecewise regressions that the Aframax slope collapses to 0.114 below 8.43 kn (not statistically different from zero) and 0.694 between 8.43 and 9.89 kn, whereas the Suezmax slope is 0.760 below 8.15 kn and 1.720 between 8.15 and 10.68 kn. On that basis, \citet{adland2020optimal} argue that a USD 200/t bunker levy would cut emissions by only 15\% under their variable elasticity rather than 36\% under a cubic law, questioning the economic and environmental merits of slow steaming and fuel levies. Noting high model $R^2$ values (above 0.8), they treat weather and noon-report measurement error as unlikely to be a major concern. \citet{berthelsen2021prediction} reach a similar conclusion across 51,826 noon reports from 88 tankers, reporting laden speed--power exponents (for propulsion power rather than fuel) as low as 0.23--0.63 below design speed and urging policy attention toward speed optimization rather than general speed reduction. Relatedly, \citet{adland2018dynamic} find limited short-run speed responsiveness to bunker prices in bulk shipping using satellite AIS observations. Taken together, these observational regressions imply far weaker fuel savings from slow steaming than the cubic law predicts, casting doubt on speed reduction and bunker levies as decarbonization tools.

Engineering and measurement research points to several operational and data-quality confounders behind these low empirical slopes rather than flat propulsion physics. \citet{adland2018energy} show that hull and propeller fouling substantially alters drag over time, with dry-docking cutting daily tanker fuel consumption by roughly 17\% and underwater cleaning by about 9\%, even though continuous fouling roughness is rarely recorded in operational logs. Notably, direct OLS on noon-report speed in that same dataset still yields a low elasticity of 1.84 overall and 1.45 when laden. \citet{prpicorsic2016influence} highlight added wave resistance, showing that rough seas cause involuntary speed loss at fixed or elevated engine load while shifting engine specific fuel oil consumption. \citet{aldous2015uncertainty} identify reporting-system error, demonstrating that manual daily noon reports aggregate changing sea states and carry far greater speed and fuel measurement uncertainty than continuous onboard data loggers. Synthesizing these pitfalls, \citet{psaraftis2023ship} deliver a sharp conceptual critique of \citet{bialystocki2016estimation}, \citet{adland2020optimal}, and \citet{berthelsen2021prediction}. They observe that speed and weather cannot be treated as independent regressors because direct regression conflates a low speed deliberately chosen by the operator with a low speed forced by heavy weather. As a remedy, \citet{psaraftis2023ship} recommend avoiding regression or reformulating sailing speed as a dependent variable driven by engine power and weather. Crucially, however, their commentary provides no empirical estimator or multi-vessel dataset to isolate deliberate speed changes from weather- and fouling-induced slowdowns in practice.

\subsection{Data-driven, interpretable, and grey-box fuel consumption models}
\label{sec:lit_foc}

Parallel to the elasticity debate, a large literature has developed data-driven ship propulsion power and fuel consumption (FOC) models to support voyage planning and operational optimization. Comprehensive surveys by \citet{yan2021data} and \citet{fan2022review} group these models into white-box physical models, black-box statistical and machine learning (ML) models, and hybrid grey-box models. Early statistical and ML studies demonstrated strong predictive accuracy from voyage logs, noon reports, and continuous onboard sensor streams, applying nonlinear regression and neural networks \citep{meng2016shipping}, LASSO regression \citep{wang2018predicting}, support vector regression for propulsion power \citep{kim2020datadriven}, and random forests fusing metocean and onboard data \citep{zhou2023predicting}. More recently, this stream has expanded into post-hoc explainable AI (XAI) to attribute predicted fuel use across operational, weather, and loading regimes \citep{handayani2023navigating, handayani2025predictive}, exploratory analysis of fuel-switching patterns and mode-specific fuel prediction in LNG/LSFO dual-fuel vessels \citep{kim2024datadriven}, and fleet-wide global pooling under strict pre-departure evaluation protocols. In particular, \citet{im2026comparative} compare 11 per-ship, adaptation-based, and global methods across 21 vessels using only inputs available before departure (explicitly excluding engine rpm and shaft power as input leakage) and intact future voyage legs, showing that a single global pooled model consistently outperforms per-ship models while noting that its partial dependence on speed rises more gently than the cubic law.

When data-driven FOC models are embedded in downstream speed, trim, or operational decision support (a predict-then-optimize workflow), existing designs split into two contrasting input architectures. The first architecture omits engine-control variables and feeds recorded vessel speed together with loading and weather features into an ML predictor that serves directly as the objective function for voyage speed optimization, as in the two-phase neural-network optimizer of \citet{du2019twophase}, the random-forest framework of \citet{yan2020development}, and the weather-forecast fusion pipeline of \citet{luo2023comparison}. Several studies explicitly exclude engine rpm because they view it as an endogenous downstream output determined by observed sailing speed, draft, and sea conditions \citep{meng2016shipping, du2019twophase, kim2024datadriven}. Even when \citet{du2019twophase} warn that good predictive fit does not guarantee speed-optimization reliability, they still treat observed speed as exogenous. The second architecture feeds vessel speed and engine telemetry jointly into black-box models. \citet{besikci2016artificial} include both ship speed and engine rpm in an ANN decision-support system and treat both as controllable operator inputs. Similarly, \citet{gkerekos2019machine} combine vessel speed, main-engine rpm, and propeller slip in tree ensembles, and \citet{karagiannidis2021datadriven} pair speed through water with shaft power, achieving predictive $R^2$ values exceeding 0.97 on automated logger data and applying these models to operational optimization or speed-change scenarios. Even grey-box optimization studies illustrate how subtle this boundary is. \citet{coraddu2017vessels} explicitly exclude shaft power and torque because holding power fixed during trim optimization is a conceptual error, yet still retain shaft rpm and controllable-pitch propeller settings alongside speed. Recognizing that engine variables substantially reduce prediction error yet are unavailable as direct pre-voyage decision inputs, \citet{wang2023novel} propose an intermediate architecture in which observed speed, trim, and weather predict engine variables as auxiliary targets before predicting fuel consumption. While effective for forecasting, that pipeline still places observed vessel speed upstream of engine controls rather than modeling engine rpm as the upstream physical lever.

Despite rapid gains in forecasting accuracy, two foundational reviews highlight unresolved methodological flaws in this literature. \citet[Section~4.4]{yan2021data} explicitly warn that endogeneity and collinearity are inadequately addressed in ship fuel prediction research, stressing that because sailing speed and engine power are jointly determined under changing sea conditions, endogeneity is inevitable in observational fuel models. \citet{fan2022review} further note that model validation remains fragmented and focused almost exclusively on predictive fit metrics ($R^2$, RMSE, MAPE). Even when predictive evaluation removes input and temporal leakage \citep{im2026comparative}, neither leakage-free pre-departure validation nor post-hoc XAI attributions verify whether a trained ML model yields physically valid counterfactual fuel responses when an operator deliberately lowers speed.

\subsection{Predictive accuracy versus causal intervention and research gaps}
\label{sec:lit_causal}

Methodological work in econometrics, data science, and transportation engineering explains why high predictive accuracy does not guarantee valid operational decisions. \citet{mullainathan2017machine} separate supervised ML prediction ($\hat{y}$) from econometric parameter estimation ($\hat{\beta}$), while \citet{athey2017beyond} demonstrates why off-the-shelf supervised ML fails for counterfactual pricing and policy decisions under endogeneity without explicit causal identification such as instrumental variables. \citet{hernan2019second} formalize this boundary into description, prediction, and counterfactual prediction (causal inference), emphasizing that predictive metrics on observational data cannot validate causal accuracy without domain causal structure. In operations research, \citet{elmachtoub2022smart} show that even without causal confounding, minimizing standard prediction error in predict-then-optimize pipelines does not generally minimize downstream decision loss under finite samples or model misspecification. Within transportation research, \citet{mannering2020big} articulate the resulting trade-off between big-data predictive power and causal identification under endogeneity and unobserved heterogeneity, and recent transport studies have begun moving from purely correlational weather--traffic models toward explicit causal inference, such as latent-confounder variational autoencoding validated against factual forecasting error \citep{li2024deep}.

In maritime fuel modeling, causal inference has only just begun to appear. Most notably, \citet{cao2026data} integrate causal discovery (DirectLiNGAM), double machine learning (DML) and causal forests, and hierarchical structural analysis on multi-source daily operational records from a single bulk carrier. While this marks a clear advance over purely predictive black-box studies, identification in \citet{cao2026data} relies on observed-covariate adjustment (conditional ignorability). As the authors explicitly acknowledge in their limitations, DML can reduce bias from observed confounders, but unobserved or coarsely documented operational states, specifically hull fouling, surface roughness, and trim or ballast conditions, can still jointly affect propulsion settings and fuel consumption, leaving residual confounding. They accordingly call for multi-vessel longitudinal datasets with richer temporal resolution.

Taken together, the three literature streams expose three concrete research gaps summarized in Table~\ref{tab:1}:

\begin{enumerate}
  \item \textbf{Unresolved empirical identification of the causal speed--fuel elasticity:} Prior empirical studies either regress fuel or propulsion power directly on recorded speed in noisy noon reports \citep{adland2020optimal, berthelsen2021prediction}, rely on observed-covariate adjustment on a single vessel without handling unobserved hull fouling or speed measurement error \citep{cao2026data}, or diagnose the confounding pitfall qualitatively without supplying an empirical estimator \citep{psaraftis2023ship}. No multi-vessel study has isolated the causal elasticity of deliberate speed changes using an exogenous propulsion control lever while testing its identifying assumptions against discrete onboard interventions.
  \item \textbf{Lack of audits of data-driven FOC models against observed engine-order changes:} Speed-only ML models \citep{yan2020development, luo2023comparison}, pre-departure pooled ML models \citep{im2026comparative}, and joint speed-plus-engine black-box models \citep{besikci2016artificial, gkerekos2019machine, karagiannidis2021datadriven} achieve strong out-of-sample predictive accuracy. Matching hourly ship-tracking data to annual fuel reports, \citet{kasahara2026modeling} show that accurate ML and unrestricted regression models can nevertheless imply attenuated speed responses relative to an engineering benchmark, and leave the cause unresolved. To our knowledge, no study has audited these standard architectures on high-frequency onboard sensor data against the fuel changes recorded when crews deliberately change engine rpm, or explained why higher predictive $R^2$ can coincide with severe counterfactual bias and sign reversal.
  \item \textbf{Lack of empirical evidence on coupling speed queries with the physical propulsion lever:} Existing ML proposals either omit engine controls (inheriting unobserved resistance confounding), treat observed speed and rpm as independent inputs, or place observed speed upstream of engine variables \citep{wang2023novel}. Whether coupling speed perturbations to engine rpm along the physical propulsion relationship restores valid slowdown predictions on real onboard speed-change events has not been empirically tested.
\end{enumerate}

\begin{table}[htbp]
\centering
\caption{Comparison of representative empirical, data-driven, and causal studies on ship fuel consumption and speed--fuel modeling.}
\label{tab:1}
\renewcommand{\arraystretch}{1.18}
\setlength{\tabcolsep}{3.0pt}
{\scriptsize
\begin{tabularx}{\textwidth}{>{\raggedright\arraybackslash}p{2.35cm} >{\raggedright\arraybackslash}p{2.85cm} >{\raggedright\arraybackslash}X >{\raggedright\arraybackslash}p{2.35cm} >{\raggedright\arraybackslash}p{2.15cm} >{\raggedright\arraybackslash}p{2.05cm}}
\toprule
\textbf{Study} & \textbf{Data and fleet scale} & \textbf{Modeling approach} & \textbf{Role of engine rpm / power} & \textbf{Handles unobserved fouling \& speed error?} & \textbf{Audits ML counterfactual slowdown?} \\
\midrule
\citet{adland2020optimal} & 16 tankers; 11,925 daily noon reports & Panel \& piecewise OLS on recorded speed & Omitted & No & No \\
\citet{berthelsen2021prediction} & 88 tankers; 51,826 daily noon reports & Added-resistance correction + speed-band regression & Omitted & No & No \\
\citet{psaraftis2023ship} & Conceptual review (no empirical dataset) & Hydrodynamic critique of direct regression & Conceptual recommendation & Conceptual only & No \\
\citet{gkerekos2019machine} & 2 vessels; 745 noon + 768 ADLM records & Black-box ML (ETR, RFR, ANN) & Direct input alongside speed and slip & No & No \\
\citet{yan2020development} & 1 bulk carrier; 242 daily noon reports & Two-stage RF prediction + speed optimization & Omitted & No & No \\
\citet{luo2023comparison} & Noon reports + AIS + ERA5 / GEFS weather forecasts & Weather-fused ML prediction + speed optimization & Omitted & No & No \\
\citet{wang2023novel} & 1 bulk carrier (80k DWT); ADLM voyage \& engine sensor data & DNN with engine data as intermediate / auxiliary output & Downstream auxiliary target of speed & No & No \\
\citet{im2026comparative} & 21 vessels; 130,369 3-h ADLM + metocean records (861 legs) & 11 per-ship, adaptation, and global pooled ML models & Excluded by pre-departure protocol & No (cleaning-days proxy; forecasting focus) & No \\
\citet{cao2026data} & 1 bulk carrier; daily multi-source records & DirectLiNGAM + DML / Causal Forest & Treated as covariate / treatment under ignorability & No (residual fouling noted as limitation) & No \\
\textbf{This study} & \textbf{21 vessels (20 bulkers, 1 tanker); 4.46M 10-min logs (157,471 3-h windows)} & \textbf{Engine-rpm IV (2SLS, DML-IV), discrete event study, \& coupled rpm-speed perturbation} & \textbf{Instrumental variable \& upstream control lever} & \textbf{Yes (unobserved resistance $U$ \& speed error $m$)} & \textbf{Yes (5 ML architectures + real-event \& synthetic audits)} \\
\bottomrule
\end{tabularx}
}
\vspace{3pt}
\parbox{\textwidth}{\scriptsize\raggedright \textit{Notes:} ADLM denotes automated data logging and monitoring; ETR, extra-trees regressor; RFR, random forest regressor; ANN, artificial neural network; DNN, deep neural network; DML, double machine learning; 2SLS, two-stage least squares.}
\end{table}

To close these three gaps, this study analyzes 4.46 million 10-minute onboard sensor records from 21 fixed-pitch-propeller vessels over 55 months (Table~\ref{tab:1}). Using engine rotational speed (rpm) as an instrumental variable and cross-checking it against discrete open-sea rpm-change events, we isolate the causal speed--fuel elasticity of intentional speed changes without requiring unobserved hull fouling, local sea resistance, or speed errors to be fully measured. We then explain formally why direct speed regressions understate this elasticity and audit five representative data-driven fuel consumption architectures on counterfactual slowdowns, real observed speed-change events, and controlled synthetic datasets. Finally, we test whether coupling speed perturbations to engine rpm along the physical propulsion relationship restores accurate slowdown responses and draw practical design and auditing principles for operational fuel models.

\section{Data and Operational Setting}
\label{sec:data}

\subsection{Data description}
\label{sec:data_desc}

Our dataset comprises 4,461,995 onboard sensor records collected at 10-minute intervals from 21 fixed-pitch-propeller vessels operated by a single shipping company over 55 calendar months (2021--2025). The fleet consists of 20 bulk carriers and one tanker spanning deadweight capacities from roughly 110,000 to 400,000 DWT. To preserve commercial confidentiality, individual vessel names, exact voyage dates, and ship-specific design particulars are removed; instead, we group the vessels into anonymized classes A--D (pooling the two single-vessel classes C and D) and report deadweight tonnages as approximate class values or ranges, as shown in Table~\ref{tab:2}. Across all vessels, the onboard data logger records propulsion, fuel, navigation, and hull-loading signals.

\begin{table}[htbp]
\centering
\caption{Fleet composition and operational data coverage.}
\label{tab:2}
\renewcommand{\arraystretch}{1.18}
\setlength{\tabcolsep}{3.8pt}
{\footnotesize
\begin{tabularx}{\textwidth}{>{\raggedright\arraybackslash}p{2.8cm} >{\raggedright\arraybackslash}p{2.9cm} >{\raggedleft\arraybackslash}p{1.2cm} >{\raggedleft\arraybackslash}p{2.1cm} >{\raggedright\arraybackslash}X >{\raggedleft\arraybackslash}p{2.0cm}}
\toprule
\textbf{Vessel class (anonymized)} & \textbf{Vessel type} & \textbf{Vessels} & \textbf{Approx. DWT (kt)} & \textbf{Propulsion} & \textbf{Median span (months)} \\
\midrule
Class A & Bulk carrier & 8 & \textasciitilde{}400 & Fixed-pitch propeller & 54 \\
Class B & Bulk carrier & 11 & \textasciitilde{}325 & Fixed-pitch propeller & 52 \\
Class C \& D (pooled) & Bulk carrier / Tanker & 2 & 110--180 & Fixed-pitch propeller & 51 \\
All vessels & 20 bulk carriers, 1 tanker & 21 & 110--400 & Fixed-pitch propeller & 52 (55 total) \\
\bottomrule
\end{tabularx}
}
\vspace{3pt}
\parbox{\textwidth}{\scriptsize\raggedright \textit{Notes:} Single-vessel classes C and D are pooled and deadweight tonnages (DWT) are reported as approximate ranges to preserve fleet confidentiality. All 21 vessels belong to a single operator and contribute 4,461,995 raw 10-minute logger observations across 55 calendar months (2021--2025).}
\end{table}

Within the onboard logs, main-engine fuel consumption ($F$) and engine rotational speed ($r$) are recorded by independent sensors (a flowmeter and an engine tachometer), which is essential for our causal design. Vessel speed is likewise measured onboard by both GPS ($V$) and an onboard speed log ($V_{\text{log}}$). To capture external sea conditions, we match each vessel's track with modeled metocean fields providing wave, wind, and ocean-current variables; adjusting GPS speed for modeled current also yields a third speed measure, estimated speed through water ($V_{\text{STW}}$). We further link operator voyage logs (departure and arrival timestamps) and maintenance records (hull and propeller cleaning dates) to segment voyages and track hull condition. Table~\ref{tab:3} summarizes all variables, measurement sources, units, and analytical roles across the merged dataset.

\begin{table}[htbp]
\centering
\caption{Summary of variables, measurement sources, and analytical roles.}
\label{tab:3}
\renewcommand{\arraystretch}{1.18}
\setlength{\tabcolsep}{3.8pt}
{\footnotesize
\begin{tabularx}{\textwidth}{>{\raggedright\arraybackslash}p{1.9cm} >{\raggedright\arraybackslash}p{3.3cm} c >{\raggedright\arraybackslash}p{2.2cm} >{\raggedright\arraybackslash}p{1.5cm} >{\raggedright\arraybackslash}X}
\toprule
\textbf{Category} & \textbf{Variable} & \textbf{Symbol} & \textbf{Source} & \textbf{Unit} & \textbf{Role in analysis} \\
\midrule
Propulsion \& fuel & Main-engine fuel oil consumption & $F$ & Onboard flowmeter & kg/h (t/day) & Outcome ($\log F$) \\
Propulsion \& fuel & Main-engine rotational speed & $r$ & Engine tachometer & rpm & Instrumental variable ($\log r$) \\
Propulsion \& fuel & Shaft power (8 vessels) & $P$ & Torque meter & kW & Independent-sensor validation \\
Propulsion \& fuel & Auxiliary-engine fuel consumption & $F_{\text{aux}}$ & Onboard flowmeter & kg/h & Total-fuel savings conversion \\
Vessel speed & Speed over ground (SOG) & $V$ & Onboard GPS & kn & Primary speed measure ($\log V$) \\
Vessel speed & Estimated speed through water (STW) & $V_{\text{STW}}$ & GPS minus model current & kn & Robustness check \\
Vessel speed & Speed-log speed through water & $V_{\text{log}}$ & Onboard speed log & kn & Measurement-error IV; robustness \\
Weather \& current & Significant wave height (linear \& squared) & $W$ & External metocean model & m, m$^2$ & Controls (2 terms) \\
Weather \& current & Head and beam wave components & $W$ & External metocean model & m & Controls (2 terms) \\
Weather \& current & Head and cross wind components & $W$ & External metocean model & m/s & Controls (2 terms) \\
Weather \& current & Along-heading current & $W$ & External metocean model & m/s & Control (1 term) \\
Loading condition & Mean draft and trim (voyage-leg median) & $W$ & Onboard draft sensors & m & Controls (2 terms) \\
Voyage \& maintenance & Departure and arrival timestamps & --- & Operator voyage log & UTC & Voyage-leg segmentation \\
Voyage \& maintenance & Days since hull and propeller cleaning (20 vessels) & --- & Operator maintenance log & days & Fouling robustness check \\
\bottomrule
\end{tabularx}
}
\vspace{3pt}
\parbox{\textwidth}{\scriptsize\raggedright \textit{Notes:} Along-heading current is computed from modeled current speed, direction, and vessel heading; draft and trim are aggregated to voyage-leg medians (Section~\ref{sec:data_clean}).}
\end{table}

\subsection{Data cleaning and sample construction}
\label{sec:data_clean}

To construct the analysis sample from the raw 10-minute logs, we first remove invalid records rather than altering or imputing sensor values. Specifically, we drop missing entries, zero-flow dropouts, and physically impossible readings (such as wave heights above 15 m, abnormal drafts, or engine rpm exceeding rated speed), along with two documented sensor-fault periods affecting a single vessel's rpm or fuel-flow meter (full bounds and sensitivity checks are in Appendix~\ref{app:b}). Raw logs also contain port stays, anchorage, harbor maneuvering, and engine start--stop transients that do not represent steady open-sea sailing. To isolate normal open-sea operation, we exclude any 10-minute record with main-engine rpm below 0.60 times the vessel's operating median or fuel flow outside 100--6,000 kg/h. We filter on engine rpm rather than on recorded vessel speed. A fixed low-speed cutoff (such as 8 kn) risks removing heavy-weather slowdowns at normal rpm while keeping fair-weather records at the same rpm. Filtering on rpm therefore avoids this selection bias and preserves the full range of sea states across open-sea engine settings.

We aggregate valid 10-minute records into 3-hour windows to dampen high-frequency sensor noise (aggregation thresholds and alternative window lengths are checked in Appendix~\ref{app:b}). We then group these windows into port-to-port voyage legs using the operator's departure and arrival logs, with unlogged intervals segmented by a fallback rule (Appendix~\ref{app:b}). Because cargo and ballast remain fixed within a voyage leg, we replace window-level draft and trim with their voyage-leg medians; this removes short-term sensor noise and speed-induced dynamic trim while capturing true vessel loading. Voyage legs also serve as the grouping unit for within- and between-leg comparisons (Section~\ref{sec:method_estimation}) and for five-fold cross-validation in our model evaluation (Section~\ref{sec:method_ml}). The resulting final sample comprises 157,471 three-hour windows across 1,009 voyage legs, as summarized in Table~\ref{tab:4}. Across the fleet, the 5th--95th percentile speed range is 9.5--14.0 kn (median 11.8 kn) and median engine rpm is 0.81 of rated rpm, placing the fleet in a slow-steaming regime below design speed.

\begin{table}[htbp]
\centering
\caption{Summary statistics of the final analysis sample (3-hour windows).}
\label{tab:4}
\renewcommand{\arraystretch}{1.18}
\setlength{\tabcolsep}{3.8pt}
{\footnotesize
\begin{tabularx}{\textwidth}{>{\raggedright\arraybackslash}X >{\raggedleft\arraybackslash}p{1.5cm} >{\raggedleft\arraybackslash}p{1.3cm} >{\raggedleft\arraybackslash}p{1.6cm} >{\centering\arraybackslash}p{2.1cm} >{\raggedleft\arraybackslash}p{1.7cm} >{\raggedleft\arraybackslash}p{1.8cm}}
\toprule
\textbf{Vessel class (anonymized)} & \textbf{3-h windows} & \textbf{Voyage legs} & \textbf{Median SOG (kn)} & \textbf{SOG 5th--95th (kn)} & \textbf{Median rpm / rated} & \textbf{Median ME FOC (t/day)} \\
\midrule
Class A & 51,151 & 286 & 11.6 & 9.3--13.7 & 0.79 & 64.0 \\
Class B & 93,339 & 550 & 12.0 & 9.6--14.1 & 0.81 & 45.0 \\
Class C \& D (pooled) & 12,981 & 173 & 12.2 & 9.7--14.0 & 0.79 & 30.8 \\
All vessels & 157,471 & 1,009 & 11.8 & 9.5--14.0 & 0.81 & 49.6 \\
\bottomrule
\end{tabularx}
}
\vspace{3pt}
\parbox{\textwidth}{\scriptsize\raggedright \textit{Notes:} Statistics are computed on the final analysis sample after applying the cleaning and engine-speed selection rules in Section~\ref{sec:data_clean}. Voyage legs are defined from operator departure--arrival logs, with unlogged intervals assigned by a fallback rule (Appendix~\ref{app:b}).}
\end{table}

\subsection{Operational patterns in speed, fuel, and engine control}
\label{sec:data_patterns}

\begin{figure}[htbp]
\centering
\includegraphics[width=0.96\textwidth,height=0.68\textheight,keepaspectratio]{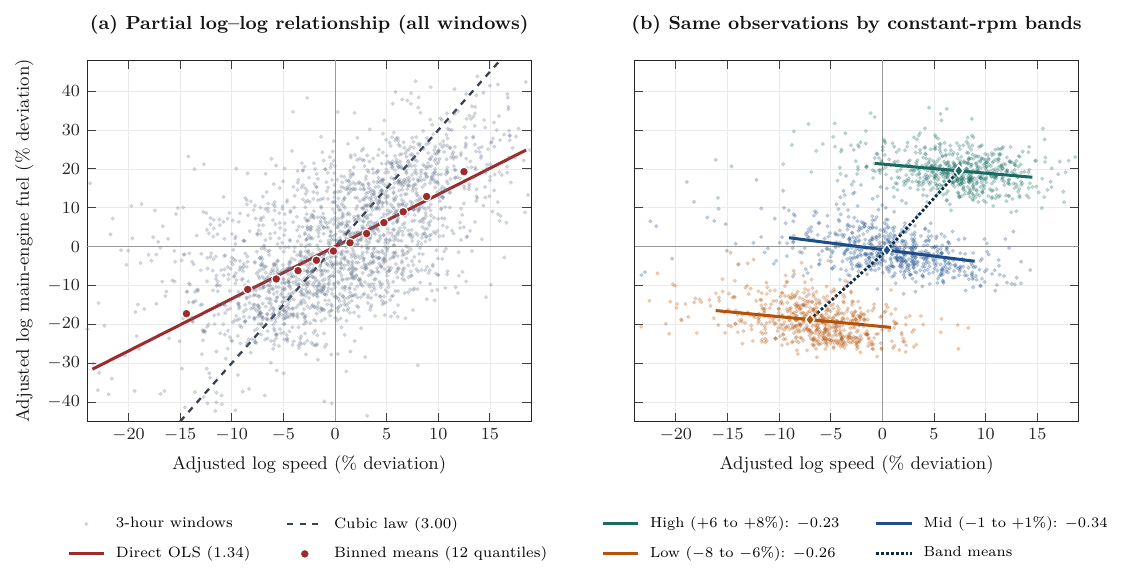}
\caption{Partial log--log relationship between recorded speed and main-engine fuel consumption across the full analysis sample ($N = 157,471$ three-hour open-sea windows from 21 vessels, Table~\ref{tab:4}). Log speed ($\log V$), log fuel ($\log F$), and log engine rpm ($\log r$) are first residualized against vessel fixed effects, voyage-leg median draft and trim, and the modeled metocean covariates in Table~\ref{tab:3} (multiplied by 100 to read as approximate percentage deviations). (a) Pooled fleet windows: the fitted OLS line (slope 1.34) and 12 speed-quantile bin means (2nd--98th percentiles) are computed on all 157,471 windows, with a random subsample of 2,200 windows plotted as background scatter alongside the cubic-law reference (3.00). (b) Same control-adjusted observations grouped into three narrow constant-rpm bands ($-8\%$ to $-6\%$, $-1\%$ to $+1\%$, and $+6\%$ to $+8\%$): within-band OLS lines (slopes $-0.26$, $-0.34$, and $-0.23$, drawn over each band's 5th--95th speed percentiles) and diamond centroids are computed on all windows in each band (connected by the dotted line), with up to 650 randomly sampled windows per band plotted in the background.}
\label{fig:1}
\end{figure}

Under the theoretical cubic law ($F \propto V^3$), main-engine fuel consumption and vessel speed are expected to follow a linear relationship in natural logarithms with a slope of 3.0. To examine this log--log relationship in our 157,471 windows while controlling for vessel size, loading, and observed weather, we fit a multiple linear regression of $\log F$ on $\log V$ together with vessel indicators, voyage-leg draft and trim, and all modeled metocean variables in Table~\ref{tab:3}. Figure~\ref{fig:1}a visualizes the partial relationship between $\log V$ and $\log F$ by plotting their log residuals after regressing each variable on those vessel, loading, and weather controls (multiplied by 100 to read as approximate percentage deviations). Even with these controls included, the regression slope on recorded speed is only 1.34, less than half the cubic-law benchmark of 3.0. This flat slope is consistent with prior empirical studies that report speed--fuel elasticities well below 3.0 in operational shipping data \citep[e.g.,][]{adland2020optimal}.

However, this study demonstrates that the flat slope does not reflect a low physical speed--fuel elasticity; instead, even after controlling for modeled weather and loading, recorded speed combines two opposing movements. Figure~\ref{fig:1}b illustrates this mechanism by grouping the same Figure~\ref{fig:1}a observations into three narrow bands of adjusted engine rpm ($\log r$), namely low (-8\% to -6\%), mid (-1\% to +1\%), and high (+6\% to +8\%), and connecting each band's mean with a dotted line. Moving from the low-rpm band to the high-rpm band, the band means climb steeply from the lower left to the upper right, showing that higher engine settings drive both speed and fuel consumption up together. Within every constant-rpm band, however, the speed--fuel slope flips negative (-0.23 to -0.34), because unmodeled disturbances such as local sea resistance, hull fouling, and local currents slow the vessel while leaving fuel consumption unchanged or higher as propeller load rises. Because a direct regression on recorded speed pools both movements together, these negative within-band slopes pull the overall estimate in Figure~\ref{fig:1}a down to 1.34.

\begin{figure}[htbp]
\centering
\includegraphics[width=0.96\textwidth,height=0.68\textheight,keepaspectratio]{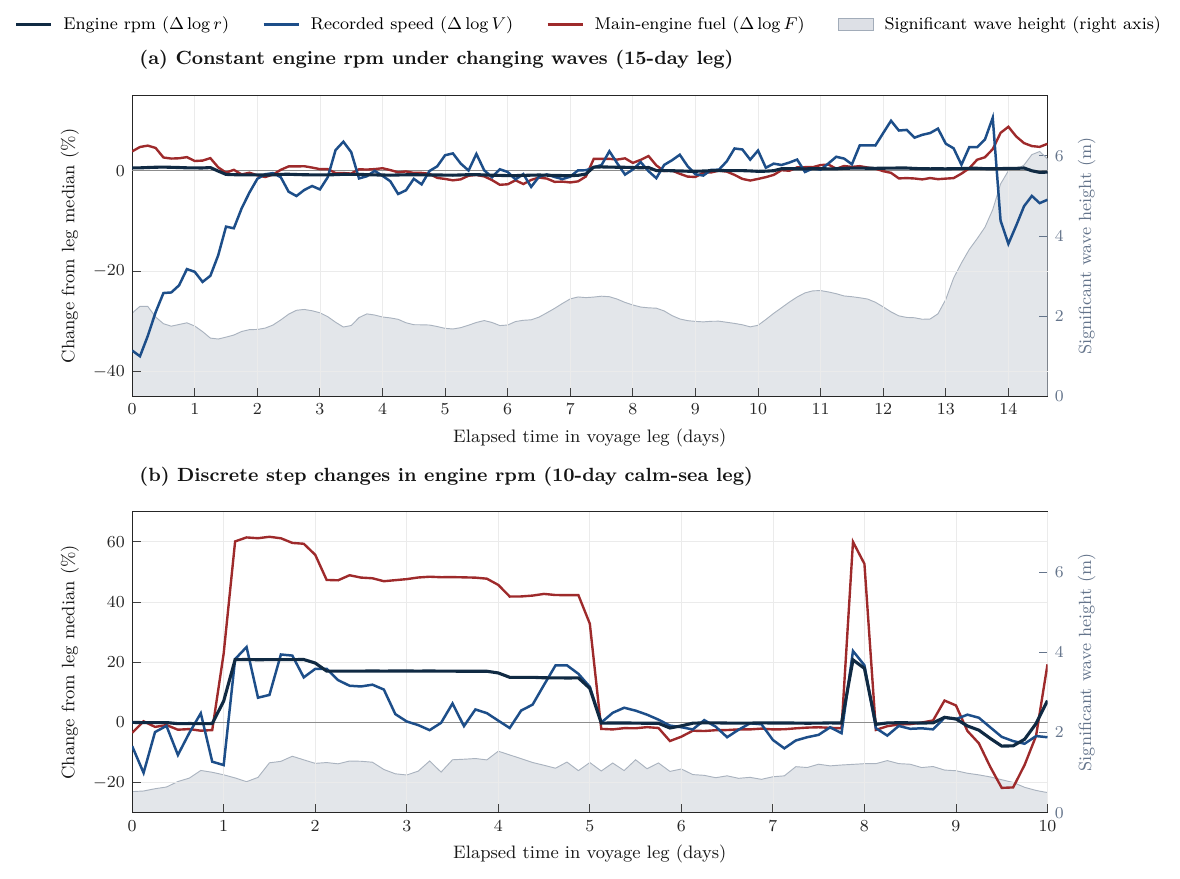}
\caption{Engine rpm as the operational control lever across two anonymized voyage legs from the 3-hour open-sea analysis sample (Table~\ref{tab:4}). (a) A 15-day leg with nearly constant engine rpm under changing wave heights. (b) A 10-day leg with discrete engine-rpm changes in calm seas.}
\label{fig:2}
\end{figure}

The contrast across and within rpm bands in Figure~\ref{fig:1}b reflects a fundamental feature of ship operation: on fixed-pitch-propeller vessels, crews set and hold engine rpm as their primary control lever, whereas vessel speed is an outcome shaped by changing sea conditions. To demonstrate this operating practice more clearly, we present operational evidence in Figure~\ref{fig:2}. Figures 2a and 2b compare two anonymized voyage legs under contrasting sea conditions and engine regimes. Figure~\ref{fig:2}a shows a 15-day leg under changing sea states in which the crew holds engine rpm within $\pm$1\% of its leg median. Despite this steady engine setting, waves exceeding 5 m near day 14 cause speed to plunge while fuel consumption rises. By contrast, Figure~\ref{fig:2}b shows a 10-day leg in calm seas with discrete step changes in engine rpm. In this leg, each rpm step produces immediate, matching steps in both speed and fuel consumption. Together, these two legs illustrate that crews hold engine rpm steady across changing seas and change speed intentionally by adjusting rpm. This operating pattern holds across the full 21-vessel fleet rather than only in these two legs: 71.0\% of all open-sea hours occur in constant-rpm stretches lasting at least 24 hours, during which recorded speed fluctuates far more than engine rpm on every vessel (detailed fleet-wide statistics are reported in Appendix~\ref{app:b}).

Taken together, Figures~\ref{fig:1} and \ref{fig:2} yield two clear conclusions for empirical fuel modeling. First, regressing fuel consumption directly on recorded speed cannot identify the fuel response to an intentional speed change, because recorded speed still mixes engine-setting changes with unmodeled disturbances even after controlling for modeled weather. Second, because crews set and hold engine rpm while sea conditions move speed around that setting, engine rpm provides the operational lever needed to isolate deliberate speed changes from those disturbances. Section~\ref{sec:method} formalizes this operational structure in a causal framework using engine rpm as an instrumental variable. Formal lead-lag tests confirming that crews do not adjust rpm to offset short-term speed drops are presented in Section~\ref{sec:res_validity}.

\section{Methodology}
\label{sec:method}

Our methodology addresses two questions raised by Section~\ref{sec:data_patterns}: how much main-engine fuel consumption changes when a crew intentionally adjusts vessel speed, and whether standard data-driven fuel models recover that response. Section~\ref{sec:method_pred_causal} contrasts observational prediction with causal intervention and explains why unobserved confounding and speed error require an instrumental-variable approach. Section~\ref{sec:method_dag_iv} presents our shared causal DAG and explains how engine rpm identifies the causal speed--fuel response as an instrumental variable. Section~\ref{sec:method_bias} formalizes the decision elasticity and decomposes why direct regressions on recorded speed underestimate it. Section~\ref{sec:method_estimation} specifies our instrumental-variable estimators, identification checks, and empirical tests of direct-regression bias, and Section~\ref{sec:method_ml} defines the five representative data-driven fuel models and validation tests.

\subsection{Observational prediction versus causal intervention}
\label{sec:method_pred_causal}

Quantitative analyses of observational data serve two fundamentally different tasks: observational prediction and causal intervention \citep{hernan2019second, mullainathan2017machine}. In ship fuel modeling, observational prediction estimates the conditional expectation $\mathbb{E}[\log F \mid V, W]$, asking what fuel consumption is expected when a vessel is passively observed sailing at speed $V$ under recorded weather and loading conditions $W$. Regression and machine-learning algorithms are built for this task, optimizing out-of-sample predictive accuracy ($R^2$ or MAPE) by exploiting every statistical association in historical logs. Causal intervention, by contrast, asks a counterfactual ``what-if'' question formalized by Pearl's $\text{do}$-operator \citep{pearl1995causal}: how much does fuel consumption change if a crew intentionally shifts speed from $V$ to $kV$ while external conditions $W$ stay fixed, written $\mathbb{E}[\log F \mid \text{do}(V), W]$? Operational speed choice, slow-steaming policy, and carbon-abatement calculations all require this interventional quantity, and models optimized for prediction cannot be assumed to recover it reliably \citep{mannering2020big}. Table~\ref{tab:5} summarizes the core differences between the two tasks.

\begin{table}[htbp]
\centering
\caption{Comparison of observational prediction and causal intervention in ship fuel modeling (adapted from \citealp{hernan2019second}; \citealp{mullainathan2017machine}).}
\label{tab:5}
\renewcommand{\arraystretch}{1.18}
\setlength{\tabcolsep}{3.8pt}
{\footnotesize
\begin{tabularx}{\textwidth}{>{\raggedright\arraybackslash}p{2.8cm} >{\raggedright\arraybackslash}X >{\raggedright\arraybackslash}X}
\toprule
\textbf{Dimension} & \textbf{Observational prediction} & \textbf{Causal intervention (this study)} \\
\midrule
Core question & What is expected fuel burn given observed speed $V$ and conditions $W$? & How much does fuel burn change if the crew intentionally changes speed from $V$ to $kV$? \\
Target quantity & Conditional expectation $\mathbb{E}[\log F \mid V, W]$ & Interventional response $\mathbb{E}[\log F \mid \text{do}(V), W]$ \\
Role of unobserved factors & Absorbed into historical fuel predictions & Biases the causal speed elasticity via confounding and speed error \\
Role of domain knowledge & Selecting candidate features and cleaning data & Specifying the physical causal graph (DAG) and an operational instrument (IV) \\
Appropriate validation & Out-of-sample $R^2$ and MAPE on observed logs & Identification checks, quasi-experimental events, and sensitivity bounds \\
\bottomrule
\end{tabularx}
}
\end{table}

Recovering a causal intervention from observational logs requires that $\mathbb{E}[\log F \mid V, W]$ equal $\mathbb{E}[\log F \mid \text{do}(V), W]$. That equivalence holds only when every confounder, meaning any third factor that simultaneously influences both speed $V$ and fuel consumption $F$, is measured and adjusted for inside $W$, and when $V$ is measured without error. Whenever unobserved confounders ($U$) or input measurement error ($m$) remain outside $W$, standard adjustment methods such as multivariable regression, matching, propensity-score weighting, or machine learning absorb those hidden disturbances into the estimated speed relationship. Because out-of-sample $R^2$ and MAPE evaluate only how accurately a model approximates $\mathbb{E}[\log F \mid V, W]$, cross-validation cannot detect this causal bias \citep{hernan2019second}. Ideally, a randomized controlled experiment would break confounding by assigning speeds independently of sea conditions, but large-scale randomization is commercially infeasible in routine shipping. Whereas quasi-experimental designs such as difference-in-differences and regression discontinuity require discrete policy shocks or sharp thresholds, continuous operational data with simultaneous unobserved confounding and measurement error call for an instrumental-variable (IV) design \citep{angrist1996identification} guided by a directed acyclic graph (DAG) that makes structural assumptions and bad-control pitfalls explicit \citep{pearl1995causal, hunermund2025causal}.

\subsection{Causal DAG and instrumental-variable identification using engine rpm}
\label{sec:method_dag_iv}

\begin{figure}[htbp]
\centering
\includegraphics[width=0.96\textwidth,height=0.68\textheight,keepaspectratio]{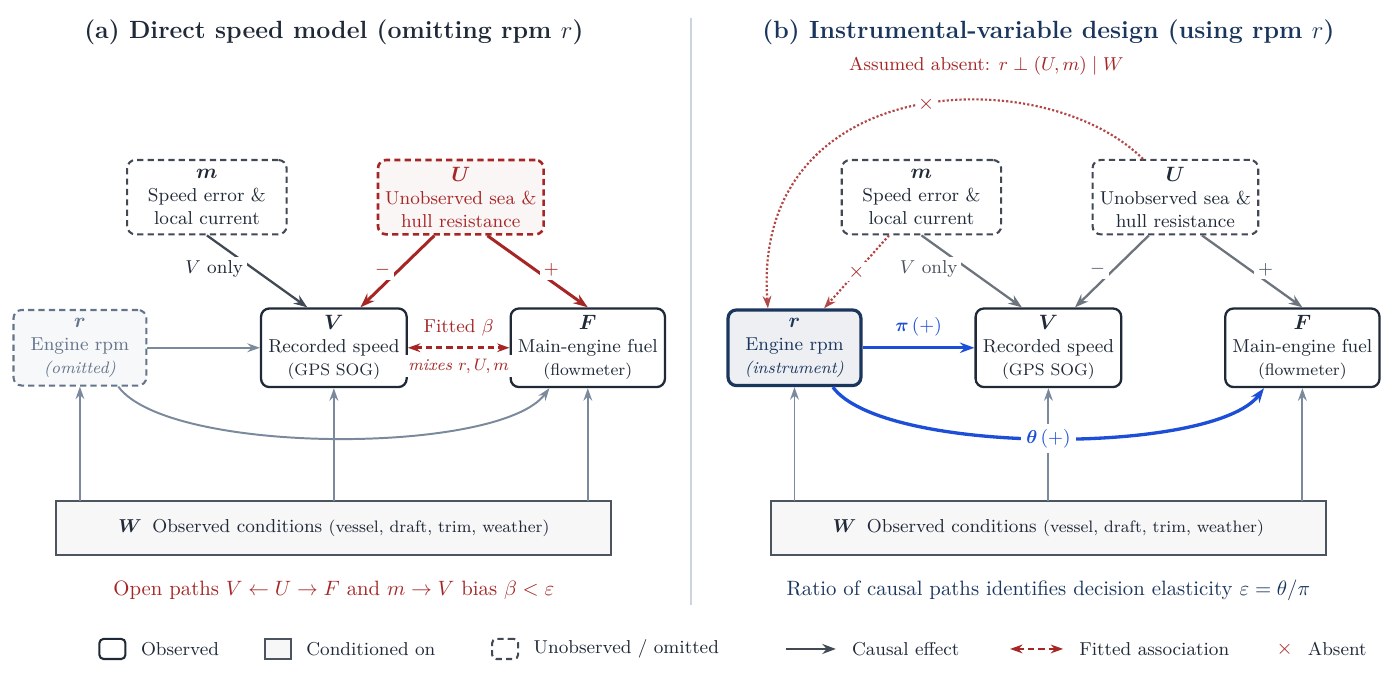}
\caption{Shared physical causal DAG comparing (a) direct speed-based fuel modeling that omits engine rpm ($r$) and estimates a confounded association $\beta$ between recorded speed ($V$) and fuel consumption ($F$) given observed conditions ($W$) against (b) our instrumental-variable design using engine rpm ($r$) to isolate the first-stage speed response ($\pi$) and reduced-form fuel response ($\theta$), identifying the decision elasticity ($\varepsilon = \theta / \pi$).}
\label{fig:3}
\end{figure}

On a fixed-pitch-propeller vessel, crews do not set speed directly; they set engine rpm ($r$), which jointly drives vessel speed ($V$) and main-engine fuel flow ($F$). Alongside $r$, observed operating conditions ($W$) and unobserved sea and hull resistance ($U$) also affect both $V$ and $F$, while unmodeled ocean currents and GPS error ($m$) shift recorded speed $V$ without affecting fuel burn (Figure~\ref{fig:3}). Even after adjusting for gridded reanalysis weather and voyage loading in $W$, key sources of resistance remain unobserved in $U$, including local wave and swell fluctuations missed by coarse weather grids and gradual hull and propeller biofouling between drydockings. Residual speed variation therefore reflects three sources with opposite speed--fuel directions: higher engine rpm ($r$) raises both speed and fuel sharply (positive slope), heavier unobserved resistance ($U$) slows the vessel while raising propeller torque and fuel burn (negative slope, Figure~\ref{fig:1}b), and speed errors ($m$) alter recorded speed without changing fuel (zero slope). Because a speed-only model omits $r$ (Figure~\ref{fig:3}a), it cannot distinguish these three cases. Fitting a single speed--fuel slope $\beta$ across all records therefore averages a steep positive slope with a negative slope and a zero slope, systematically pulling $\beta$ below the true decision elasticity $\varepsilon$. Simply adding $r$ as an ordinary control variable alongside $V$ does not solve this either: holding $r$ fixed removes deliberate speed variation altogether, leaving only the negative and zero slopes driven by $U$ and $m$.

Instrumental-variable identification resolves this problem on the exact same physical graph by using engine rpm ($r$) as an instrument rather than a control variable (Figure~\ref{fig:3}b). Rather than removing deliberate rpm variation (as controlling for $r$ does) or mixing all three sources together (as omitting $r$ does), the IV design uses $r$ to isolate only the speed and fuel changes generated by the crew's intentional engine orders. Valid identification requires two conditions. First, for relevance, engine rpm must strongly drive both vessel speed and main-engine fuel flow, a direct physical property of fixed-pitch-propeller propulsion. Second, for independence, conditional on observed conditions $W$, engine rpm must not systematically react to unobserved resistance $U$ or speed errors $m$ (crossed dotted paths in Figure~\ref{fig:3}b), a working assumption consistent with crews holding rpm steady across multi-day stretches even in waves exceeding 5 m (Figure~\ref{fig:2}). When both conditions hold, unobserved waves, biofouling, and current errors do not systematically move with $r$ and cancel out on average when we measure how a 1\% change in rpm shifts vessel speed ($\pi$, the first-stage response) and fuel flow ($\theta$, the reduced-form response). Achieving a 1\% intentional change in speed therefore requires adjusting rpm by $(1/\pi)$\%, which changes fuel consumption by $(\theta / \pi)$\%, yielding the decision elasticity $\varepsilon = \theta / \pi$. This ratio recovers the causal fuel elasticity of an intentional speed change without requiring every hidden resistance factor or current error to be measured. Because crews may still adjust rpm in specific situations, such as cutting power in severe storms or raising rpm to recover delays caused by fouling or head currents, we formalize potential violations of independence in Section~\ref{sec:method_estimation} and test them empirically in Section~\ref{sec:res_validity}.

\subsection{Decision elasticity and bias decomposition}
\label{sec:method_bias}

Formalizing the causal graph in Figure~\ref{fig:3}b, we define the decision elasticity $\varepsilon$ as the ratio of the fuel response $\theta$ to the speed response $\pi$ under an intentional rpm intervention:

\begin{equation}
\label{eq:1}
\varepsilon \equiv \frac{\theta}{\pi} = \frac{\partial \mathbb{E}[\log F \mid \text{do}(r), W] / \partial \log r}{\partial \mathbb{E}[\log V \mid \text{do}(r), W] / \partial \log r}
\end{equation}

where $\text{do}(r)$ denotes a deliberate intervention on engine rpm. Because $\varepsilon$ is defined directly as the ratio of the total fuel effect $\theta$ to the total speed effect $\pi$ of changing $r$, every coupled physical adjustment within the engine--propeller system belongs inside $\theta$ by definition, without requiring a classical exclusion restriction in which $r$ affects $F$ only through $V$.

By contrast, a conventional regression of fuel flow on recorded speed (Figure~\ref{fig:3}a) estimates a different quantity: the observational prediction slope $\beta$. Let $\tilde{v}$, $\tilde{f}$, and $\tilde{r}$ denote $\log V$, $\log F$, and $\log r$ after removing vessel fixed effects and the linear effects of the observed conditions $W$. The prediction slope $\beta$ is defined in Eq.~\eqref{eq:2}:

\begin{equation}
\label{eq:2}
\beta = \frac{\text{Cov}(\tilde{v}, \tilde{f})}{\text{Var}(\tilde{v})}
\end{equation}

This slope measures how much higher average fuel consumption is in sailing windows whose recorded speed is 1\% higher under the same vessel, loading, and modeled weather conditions. Contrasting Eq.~\eqref{eq:1} and Eq.~\eqref{eq:2} clarifies the scope of our evaluation: $\beta$ is the appropriate target for forecasting fuel burn under observed speed and weather, whereas $\varepsilon$ is the required target for speed optimization, slow-steaming policy, and carbon-abatement calculations. Our study therefore does not question the predictive accuracy of data-driven fuel models on observed logs, but tests whether they recover $\varepsilon$ when queried for intentional speed changes.

Combining Eq.~\eqref{eq:1} and Eq.~\eqref{eq:2} yields an exact formula quantifying how far $\beta$ falls below $\varepsilon$. Using the adjusted log variables $\tilde{v}$, $\tilde{f}$, and $\tilde{r}$, we decompose speed and fuel into their rpm-driven and unobserved components, $\tilde{v} = \pi \tilde{r} + e$ and $\tilde{f} = \theta \tilde{r} + u$, with variances $\sigma_{\tilde{r}}^2 = \text{Var}(\tilde{r})$ and $\sigma_e^2 = \text{Var}(e)$. When $r$ does not react to $U$ or $m$ given $W$, $\tilde{r}$ is uncorrelated with the unobserved residuals $e$ and $u$, so $\text{Cov}(\tilde{r}, e) = \text{Cov}(\tilde{r}, u) = 0$. Substituting $\tilde{v}$ and $\tilde{f}$ into Eq.~\eqref{eq:2}, expanding the covariance and variance, and rewriting $\pi \theta = \pi^2 (\theta / \pi)$ yields Eq.~\eqref{eq:3}:

\begin{equation}
\label{eq:3}
\begin{aligned} \beta &= \frac{\text{Cov}(\pi \tilde{r} + e,\; \theta \tilde{r} + u)}{\text{Var}(\pi \tilde{r} + e)} = \frac{\pi \theta \sigma_{\tilde{r}}^2 + \text{Cov}(e, u)}{\pi^2 \sigma_{\tilde{r}}^2 + \sigma_e^2} \\ &= \underbrace{\frac{\pi^2 \sigma_{\tilde{r}}^2}{\pi^2 \sigma_{\tilde{r}}^2 + \sigma_e^2}}_{s} \cdot \underbrace{\frac{\theta}{\pi}}_{\varepsilon} + \underbrace{\frac{\sigma_e^2}{\pi^2 \sigma_{\tilde{r}}^2 + \sigma_e^2}}_{1 - s} \cdot \underbrace{\frac{\text{Cov}(e, u)}{\sigma_e^2}}_{\kappa} = s \cdot \varepsilon + (1 - s) \cdot \kappa \end{aligned}
\end{equation}

Eq.~\eqref{eq:3} shows that the direct regression slope $\beta$ is a weighted average of two opposite slopes, $\varepsilon$ and $\kappa$, weighted by $s \in [0, 1]$ and $1 - s$. Here, $s$ is the share of residual speed variance driven by deliberate engine-rpm changes, while $1 - s$ is the share driven by unobserved disturbances ($e$). The term $\kappa = \text{Cov}(e, u) / \sigma_e^2$ is the fixed-rpm speed--fuel slope: it measures by what percentage fuel flow changes for each 1\% difference in recorded speed when the crew holds engine rpm steady under the same vessel, loading, and modeled weather conditions $W$. Recall from Figure~\ref{fig:1}b that within every constant-rpm band, this speed--fuel slope was clearly negative (-0.23 to -0.34). Physically, $\kappa$ is negative because once rpm is fixed, a higher recorded speed no longer reflects an intentional speedup; instead, it reflects lighter unobserved resistance ($U$), where calmer local seas or a cleaner hull allow the vessel to sail faster while requiring less propeller torque and fuel (making $\text{Cov}(e, u) < 0$). Unmodeled currents and GPS error ($m$) act differently: they inflate the disturbance variance $\sigma_e^2$ without changing $\text{Cov}(e, u)$. Although this speed noise dilutes the magnitude of $\kappa$ toward zero, it simultaneously lowers the rpm variance share $s$ and pulls the overall regression slope $\beta$ further below $\varepsilon$. Consequently, $\beta$ is not a physical constant of the vessel, but a sample-dependent mixture of positive $\varepsilon$ and negative $\kappa$ that shifts with $s$, guaranteeing $\beta < \varepsilon$ whenever unobserved speed disturbances are present ($s < 1$).

\subsection{Instrumental-variable estimation and diagnostic tests}
\label{sec:method_estimation}

To estimate the decision elasticity $\varepsilon$ from operational data and test the causal mechanism in Sections 4.2 and 4.3, this section lays out four empirical steps. Section~\ref{sec:method_panel} specifies our fleet-wide panel estimators across 3-hour and multi-day horizons together with vessel-clustered confidence intervals. Section~\ref{sec:method_events} introduces a quasi-experimental event analysis of abrupt open-sea rpm changes to test pre-change dynamics, directional symmetry, and real-input model recovery. Section~\ref{sec:method_validity} defines the behavioral checks, nonlinear-weather and alternative-sensor validations, and sensitivity bounds used to test whether hidden bias could distort our estimates. Finally, Section 4.4.4 outlines the time-averaging and dual-sensor analyses used to test Eq.~\eqref{eq:3} empirically and separate speed error ($m$) from unobserved resistance ($U$).

\subsubsection{Fleet-wide panel estimation}
\label{sec:method_panel}

To estimate the fleet-wide decision elasticity across our 157,471 three-hour observations, our baseline specification regresses $\log V_{it}$ and $\log F_{it}$ separately on engine rpm ($\log r_{it}$), vessel-specific dummy intercepts ($\alpha_i$, vessel fixed effects), and the nine observed condition terms $W_{it}$ from Table~\ref{tab:3}, and takes their ratio:

\begin{equation}
\label{eq:4}
\begin{aligned} \log V_{it} &= \alpha_{i}^{(v)} + \pi \log r_{it} + W_{it}^{\top} \gamma^{(v)} + e_{it}, \\ \log F_{it} &= \alpha_{i}^{(f)} + \theta \log r_{it} + W_{it}^{\top} \gamma^{(f)} + u_{it}, \\ \hat{\varepsilon} &= \frac{\hat{\theta}}{\hat{\pi}} \end{aligned}
\end{equation}

Including a dummy intercept $\alpha_i$ for each vessel absorbs permanent differences in hull size, engine rating, and propeller design across the 21 ships, ensuring that $\hat{\pi}$ and $\hat{\theta}$ are identified solely from changes within the same vessel. In constructing $W_{it}$, we strictly exclude post-decision variables that move with engine rpm (onboard relative wind, window-level trim, engine load, shaft power, and rpm itself), because conditioning on them would absorb part of the causal effect of $r$.

Because the baseline specification in Eq.~\eqref{eq:4} pools both within-voyage rpm changes and across-voyage rpm differences, our estimate could in principle reflect either slow-moving hull fouling and voyage-plan differences across legs or short-term weather reactions within a leg. To isolate each source of variation separately, we pair Eq.~\eqref{eq:4} with three complementary panel specifications:

\begin{itemize}
  \item \textbf{Within-leg rpm variation:} To test whether slow-moving differences across voyages (such as hull fouling accumulated between drydockings or differing commercial voyage plans) drive our baseline estimate, this specification replaces the vessel dummy intercepts in Eq.~\eqref{eq:4} with a separate dummy intercept for every port-to-port voyage leg. Removing each leg's own average ensures that different voyages of the same ship are never compared against one another. Instead, $\hat{\pi}$ and $\hat{\theta}$ are identified solely from engine-rpm adjustments made within the same voyage leg, over which hull condition and voyage plans remain effectively fixed.
  \item \textbf{Across-leg rpm variation:} To test whether brief storms or transient delay recovery within a voyage distort the baseline, this specification aggregates the dataset itself to one averaged observation per long voyage leg (at least 40 three-hour observations, or five days at sea) while keeping the vessel dummy intercepts. Averaging across five or more days dilutes and cancels out short-term rpm adjustments lasting a few hours, whereas commercial differences in target sailing speed across voyages remain intact in the leg averages. Comparing long-leg averages of the same vessel therefore identifies the elasticity purely from multi-day voyage-speed differences rather than short-term weather reactions.
  \item \textbf{Excluding same-day rpm variation:} To block same-day rpm reactions to local storms without aggregating away 3-hour weather variation, this specification keeps all 3-hour observations and vessel dummy intercepts in Eq.~\eqref{eq:4} but replaces the window-level rpm instrument ($\log r_{it}$) with the vessel's mean rpm on all other days of the same leg (excluding the current day). Because crews maintain a voyage's target engine setting across multi-day stretches (Figure~\ref{fig:2}), the other-days mean still strongly predicts today's planned speed and fuel burn, preserving instrument relevance. At the same time, any temporary rpm reduction triggered by a local storm on the current day is excluded from the other-days average, severing same-day weather feedback while retaining full 3-hour weather controls.
\end{itemize}

If slow-moving hull fouling across voyages or short-term weather reactions within voyages were distorting Eq.~\eqref{eq:4}, these three specifications would diverge from the baseline. Comparing all four therefore shows how far our estimate depends on the source of rpm variation.

Beyond obtaining the point estimate $\hat{\varepsilon} = \hat{\theta} / \hat{\pi}$ in each of these four specifications, quantifying estimation uncertainty reliably requires addressing three statistical challenges in turn. First, running Eq.~\eqref{eq:4} as two separate regressions estimates $\hat{\theta}$ and $\hat{\pi}$ individually without accounting for the joint uncertainty of their ratio $\hat{\varepsilon} = \hat{\theta} / \hat{\pi}$. We therefore implement all four specifications via two-stage least squares (2SLS), which predicts speed from engine rpm in the first stage and regresses fuel flow on that predicted speed in the second stage; with one instrument, 2SLS produces the identical point estimate $\hat{\theta} / \hat{\pi}$ while estimating $\varepsilon$ as a single parameter. Second, although our panel contains 157,471 three-hour windows, consecutive windows on the same ship share weather and operating conditions over many days, so treating windows as independent would severely understate uncertainty; inference must therefore treat each vessel ($G = 21$) as one independent cluster. Third, conventional cluster-robust standard errors rely on large-cluster approximations and can still understate uncertainty with only 21 vessels, especially when cluster sizes or leverages vary \citep{mackinnon2023cluster} and for 2SLS ratio estimates. We therefore compute 95\% confidence intervals using the clustered 2SLS wild restricted efficient (WRE) bootstrap with Webb six-point weights and 9,999 replications \citep{roodman2019fast}. Finally, following few-cluster diagnostic guidance \citep{mackinnon2023cluster}, we verify that our baseline interval is not overly narrow due to a single influential ship or shared sister-vessel designs by cross-checking it with a leave-one-vessel-out cluster jackknife (the 2SLS analog of CV3) and by grouping vessels with identical propellers and rated engines into six design families (Appendix~\ref{app:a}). To examine heterogeneity across ships and operating regimes in Section~\ref{sec:res_hetero}, we also apply Eq.~\eqref{eq:4} separately by vessel, vessel class, calendar year, loading state, sea state, and rpm split, and use constant-elasticity simulations to test whether weather selection alone can produce the apparent low-speed flattening in speed-band regressions (Appendix~\ref{app:b}).

\subsubsection{Quasi-experimental discrete rpm-change events}
\label{sec:method_events}

While the panel regressions in Section~\ref{sec:method_panel} capture both within-leg and across-leg variation across the full fleet, they are static regressions that compress the time ordering of operational changes and leave three gaps. First, a static panel regression cannot directly verify over time whether weather-induced speed drops precede rpm adjustments (reverse causality). Second, pooling all rpm fluctuations into a single average slope cannot test whether speedups and slowdowns produce symmetric fuel responses or whether a constant elasticity holds across large speed changes. Third, auditing data-driven fuel models in Section~\ref{sec:method_ml} requires an observed real-input benchmark of genuine open-sea speed changes rather than synthetic counterfactual speed queries alone. To address all three objectives simultaneously, we introduce a quasi-experimental event design that isolates abrupt open-sea engine-order step changes (Figure~\ref{fig:2}b).

Using our 3-hour panel observations, each event pairs a steady pre-change observation ($t - 1$) with a steady post-change observation ($t + 1$) in the same voyage leg. We omit the intervening transition period ($t$) during which the crew adjusts rpm so that transient acceleration or deceleration does not contaminate the steady-state comparison. Because adjacent observations are 3 hours apart, $t - 1$ and $t + 1$ are separated by 6 hours, a narrow interval that also minimizes gradual within-leg drift in bunker weight and hull state. We retain non-overlapping pairs in which rpm varies by at most 2\% within both $t - 1$ and $t + 1$ and changes by at least 3\% between them, and estimate the decision elasticity from their weather-adjusted pre--post differences:

\begin{equation}
\label{eq:5}
\begin{aligned} \Delta \log V_{e} &= \pi_{\Delta} \Delta \log r_{e} + \Delta W_{e}^{\top} \gamma_{\Delta}^{(v)} + \Delta e_{e}, \\ \Delta \log F_{e} &= \theta_{\Delta} \Delta \log r_{e} + \Delta W_{e}^{\top} \gamma_{\Delta}^{(f)} + \Delta u_{e}, \\ \hat{\varepsilon}_{\Delta} &= \frac{\hat{\theta}_{\Delta}}{\hat{\pi}_{\Delta}} \end{aligned}
\end{equation}

Four diagnostic checks accompany Eq.~\eqref{eq:5} to validate its causal interpretation. First, we trace average rpm, speed, and fuel trajectories from 6 hours before to 12 hours after the transition period ($t$): a pre-change speed drop before hour 0 would indicate that crews adjust rpm reactively after losing speed, whereas flat pre-trends followed by a simultaneous step in rpm, speed, and fuel confirm an intentional engine order. Second, we estimate Eq.~\eqref{eq:5} separately for speedup and slowdown events: a wide gap would signal asymmetric or state-dependent engine responses, whereas similar slopes would be consistent with one elasticity for both acceleration and slow steaming. Third, we re-estimate Eq.~\eqref{eq:5} across stricter and looser event definitions (step thresholds of 2\% and 5\%, pre--post gaps of 9 and 12 hours, events with flat rpm for an extra 6 hours before and after, events with minimal weather change, and events without the 2\% steadiness requirement), where stable estimates indicate that the result does not hinge on one event definition. Fourth, we apply Eq.~\eqref{eq:5} as a placebo test to steady 6-hour pairs with rpm changes below 0.5\%: a steep slope here would signal spurious differencing bias, whereas a collapsed slope confirms that the event elasticity arises specifically from deliberate engine-order changes.

\subsubsection{Validating engine rpm as an instrument and sensitivity to hidden bias}
\label{sec:method_validity}

Unbiased identification in Eqs.~\eqref{eq:4}--\eqref{eq:5} requires that engine rpm does not systematically react to unobserved resistance or speed errors given $W$, written $r \perp (U, m) \mid W$ (Figure~\ref{fig:3}b), and that our estimates do not stem from modeling or measurement artifacts. We evaluate these threats through three sets of observational checks:

\begin{itemize}
  \item \textbf{Crew reactions to speed drops and weather:} Because $U$ and $m$ are unobserved, we test crew reactions through two observable proxies. First, because any speed drop left unexplained by rpm and $W$ (the residual $e$ in Eq. 3) reflects the combined impact of $U$ and $m$, we run directional lead-lag regressions comparing whether a speed drop triggers an rpm increase over the next 1 hour, 6 hours, or 1 day against whether an rpm change shifts speed over the next hour. A large rpm increase after a speed drop would indicate that crews adjust rpm directly in response to speed losses, violating our instrumental-variable independence assumption, whereas a near-zero response confirms that rpm drives speed rather than reacting to it. Second, reusing the existing metocean variables (wave, wind, and current variables in $W$, Table~\ref{tab:3}, with no new data), we regress engine rpm ($\log r$), speed ($\log V$), and fuel flow ($\log F$) on weather shifts within each voyage leg. A drop in $\log r$ under heavier weather would indicate that crews cut rpm in rough seas, whereas a near-zero $\log r$ response even as weather cuts speed and raises fuel flow confirms that engine orders stay independent of sea-state changes.
  \item \textbf{Omitted weather, hull fouling, and nonlinear effects:} Even if crews do not react to short-term weather, our IV estimate could still be biased if omitted sea or hull-fouling confounders correlate with rpm, or if linear weather controls in Eq.~\eqref{eq:4} miss nonlinear resistance. Keeping the baseline GPS and fuel sensors fixed, we test omitted-variable bias by first leaving observed weather and hull-cleaning controls out of the regression and then adding them block by block. Specifically, starting from vessel dummy intercepts alone, we first add loading (draft and trim), which is essential because ballast and laden voyages differ systematically in both hull displacement and operating rpm; we then add baseline weather, expanded weather terms (squares, loading interactions, and wave period), and days since hull and propeller cleaning from maintenance logs. If crews systematically chose different rpm in rougher seas or with fouled hulls, omitting these observed factors would bias $\hat{\varepsilon}$ and adding them would shift it noticeably. Conversely, if $\hat{\varepsilon}$ stays constant whether observed weather and hull-cleaning controls are omitted or included (even as direct speed regression shifts sharply), that demonstrates that engine rpm does not move with observed sea and hull conditions, making confounding by remaining unmeasured weather or fouling unlikely. Finally, because hand-specified polynomials could still miss complex nonlinear wave--wind--loading interactions, we estimate a Neyman-orthogonal partially linear Double/Debiased Machine Learning IV model (DML-IV; \citealp{chernozhukov2018double}), using cross-fitted gradient-boosted trees to remove nonlinear weather effects from $\log V$, $\log F$, and $\log r$ before recomputing the IV ratio; close agreement with the linear baseline confirms that linear weather controls do not distort $\hat{\varepsilon}$.
  \item \textbf{Sensor errors and reporting-system dependence:} Even when crew behavior and weather controls are sound, our IV estimate could still be distorted by GPS ground-speed quirks, fuel-flowmeter calibration errors, or sampling artifacts specific to automated 10-minute loggers. Keeping the baseline control specification fixed, we replace the measurement sensors and reporting system directly to test each channel. First, because GPS speed over ground includes ocean currents (to which crews could react slightly), we replace $\log V$ with two water-referenced speed measures that strip out currents: modeled-current speed through water ($V_{\text{STW}}$) and the onboard speed log ($V_{\text{log}}$). Second, because fuel flowmeters can reflect meter calibration drift or engine-efficiency curvature rather than hull resistance, we replace main-engine fuel flow ($\log F$) with independent shaft-power readings ($\log P$, kW) from onboard torque meters to measure the mechanical propulsion elasticity directly. Third, because automated high-frequency loggers differ in sampling and aggregation from standard maritime records, we re-estimate Eq.~\eqref{eq:4} on manual daily noon reports, which record the same onboard instruments once a day under a separate reporting procedure. If our baseline elasticity were driven by ocean-current bias in GPS, flowmeter errors, or logger-specific artifacts, $\hat{\varepsilon}$ would shift noticeably under these replacements; obtaining consistent estimates across water-referenced speeds, shaft-power torque meters, and manual noon reports indicates that it is not produced by one speed measure, the flowmeter, or the recording format.
\end{itemize}

Because observational checks cannot prove zero hidden confounding, we also apply the plausibly exogenous IV framework \citep{conley2012plausibly} to quantify how large an unobserved bias would have to be to overturn our conclusions. Suppose unmeasured sea states or currents still distort the first-stage speed response $\hat{\pi}$ by an unknown bias $\delta$. Cutting rpm in uncaptured storms inflates $\hat{\pi}$ ($\delta > 0$, making the true elasticity higher), whereas raising rpm against rough seas to recover delays deflates $\hat{\pi}$ ($\delta < 0$, making it lower). Under uncaptured sea resistance, that same hidden shift moves fuel flow in the opposite direction by $\kappa' \delta$, where $\kappa' < 0$ is the pure sea-resistance fixed-rpm slope estimated in Section 4.4.4; under uncaptured currents alone, fuel ($\hat{\theta}$) is unaffected. Subtracting these hypothetical biases yields the bias-adjusted elasticity under each channel in Eq.~\eqref{eq:6}:

\begin{equation}
\label{eq:6}
\varepsilon_{\text{sea}}(\delta) = \frac{\hat{\theta} - \kappa' \delta}{\hat{\pi} - \delta}, \qquad \varepsilon_{\text{curr}}(\delta) = \frac{\hat{\theta}}{\hat{\pi} - \delta}
\end{equation}

Using Eq.~\eqref{eq:6}, we compute the breakdown bias $\delta$ (as a percentage of $\hat{\pi}$) required to shift $\hat{\varepsilon}$ up to the cubic law ($\varepsilon = 3.0$), or down to $\varepsilon = 2.0$, the direct regression slope ($\beta$), or the fuel-per-mile savings boundary ($\varepsilon = 1.0$). A small breakdown bias would leave our conclusion fragile to unobserved confounding, whereas an implausibly large breakdown bias confirms that our main finding is robust.

\subsubsection{Empirical decomposition of direct-regression bias}

In Eq.~\eqref{eq:3}, direct-regression bias ($\beta = s \cdot \varepsilon + (1 - s) \cdot \kappa$) depends on the rpm share ($s$) of residual speed variation and on how the remaining $(1 - s)$ disturbance splits between speed errors ($m$) and unobserved resistance ($U$). Using the vessel-clustered framework from Section~\ref{sec:method_panel}, we test both elements empirically. First, to test the role of $s$, we re-estimate $\beta$, $\varepsilon$, $s$, and $\kappa$ across 3-hour, daily, and voyage-leg averaging periods, as longer averaging cancels out short-term wave and current swings while preserving multi-day rpm choices. If direct speed regression captured a fixed physical slope, $\beta$ would stay flat across averaging periods; if Eq.~\eqref{eq:3} governs the bias, longer averaging will raise $s$ and pull $\beta$ upward toward a stable $\varepsilon$ while deepening $\kappa$. Second, to separate $m$ from $U$, we apply 2SLS using the onboard speed log ($\log V_{\text{log}}$) as an instrument for GPS speed ($\log V$). Because unmodeled currents and GPS noise distort GPS alone whereas uncaptured resistance slows both sensors together, the increase from direct GPS regression ($\beta$) to speed-log IV isolates $m$, and the remaining gap to engine-rpm IV ($\varepsilon$) isolates $U$: a large initial jump would imply speed measurement error dominates bias, whereas a modest jump leaving most of the gap unresolved shows that unobserved hydrodynamic resistance $U$ is the primary driver. Repeating this dual-sensor estimator at fixed rpm also yields the pure sea-resistance slope ($\kappa'$) used in Eq.~\eqref{eq:6}.

\subsection{Fuel consumption models and validation design}
\label{sec:method_ml}

To evaluate whether standard data-driven fuel models recover the decision elasticity $\varepsilon$, we compare five representative specifications trained to predict $\log F$ following established maritime fuel-modeling designs \citep{gkerekos2019machine, yan2020development}. All models are evaluated using five-fold cross-validation grouped by voyage leg, holding entire port-to-port legs out together so that temporal proximity across adjacent 3-hour windows cannot leak into test predictions. Out-of-fold predictive accuracy is summarized by overall $R^2$, within-vessel $R^2$, and mean absolute percentage error (MAPE).

Table~\ref{tab:6} summarizes the five specifications, chosen to test whether algorithm choice, monotonicity constraints, rpm inclusion, or a second speed sensor can overcome observational speed bias. Models A--C and E use gradient-boosted trees (LightGBM) with vessel identity and 11 planning-stage weather and loading features (the Table~\ref{tab:3} weather and loading variables plus wave period, total wind speed, and current magnitude; full hyperparameter and feature details are in Appendix~\ref{app:a}), while Model D provides a classical log-linear regression benchmark on the same features plus squared wave height.

\begin{table}[htbp]
\centering
\caption{Summary of the five data-driven fuel consumption models evaluated (target: $\log F$).}
\label{tab:6}
\renewcommand{\arraystretch}{1.18}
\setlength{\tabcolsep}{3.8pt}
{\footnotesize
\begin{tabularx}{\textwidth}{>{\raggedright\arraybackslash}p{1.45cm} >{\raggedright\arraybackslash}p{2.6cm} >{\raggedright\arraybackslash}p{4.3cm} >{\raggedright\arraybackslash}X}
\toprule
\textbf{Model} & \textbf{Algorithm} & \textbf{Core inputs beyond vessel and 11 weather/loading features} & \textbf{Analytical role} \\
\midrule
Model A & LightGBM & Recorded GPS speed ($V$) & Standard voyage-planning ML model \\
Model B & LightGBM (monotone) & Recorded GPS speed ($V$), non-decreasing speed constraint & Tests whether physical monotonicity fixes attenuation \\
Model C & LightGBM & Recorded GPS speed ($V$) + engine rpm ($r$) & Onboard monitoring and anomaly-detection model \\
Model D & Log-linear regression & $\log V$ (+ squared wave height, vessel fixed effects) & Classical statistical regression benchmark \\
Model E & LightGBM & Recorded GPS speed ($V$) + speed-log STW ($V_{\text{log}}$) & Tests whether a second speed sensor corrects bias \\
\bottomrule
\end{tabularx}
}
\end{table}

We evaluate whether each trained model recovers the true speed--fuel response through three tests, followed by a synthetic diagnostic. First, to mirror how voyage-optimization and slow-steaming calculators query a trained fuel model, we hold all non-speed features $X_i$ fixed, scale speed to $k V_i$ (evaluating 5\% and 10\% slowdowns at $k = 0.95$ and $k = 0.90$, as well as 10\% speedups at $k = 1.10$), and compute the average implied speed--fuel elasticity across all $N$ observations in Eq.~\eqref{eq:7}:

\begin{equation}
\label{eq:7}
\hat{\varepsilon}_{\text{implied}}(k) = \frac{1}{N} \sum_{i=1}^N \frac{\hat{f}(k V_i, X_i) - \hat{f}(V_i, X_i)}{\log k}
\end{equation}

where $\hat{f}(V, X)$ denotes the model's predicted $\log F$. To verify that any flat response is not merely tree extrapolation outside historical data, we report Eq.~\eqref{eq:7} both across the full sample and restricted to observations where the counterfactual speed $k V_i$ remains within each vessel's observed operating range. For Model C, which includes engine rpm as an input, we contrast a naive speed-only perturbation holding rpm fixed against a physically coupled perturbation that shifts rpm simultaneously by $k^{1/\hat{\pi}}$. Under our causal graph, shifting speed at fixed rpm should collapse or flip negative because it traces the fixed-rpm resistance slope $\kappa$, whereas coupling rpm with speed should recover $\varepsilon$.

Second, to make the operational consequence concrete for routing and carbon-abatement decisions, we translate each implied elasticity into fuel savings per nautical mile over a fixed route distance. Because transit time scales inversely with speed ($k^{-1}$), daily fuel burn and fuel per nautical mile scale according to Eq.~\eqref{eq:8}:

\begin{equation}
\label{eq:8}
\frac{F_{\text{day}}(kV)}{F_{\text{day}}(V)} = k^{\varepsilon}, \qquad \frac{F_{\text{mile}}(kV)}{F_{\text{mile}}(V)} = k^{\varepsilon - 1}
\end{equation}

Whenever $\varepsilon \le 1$, slowing down fails to save fuel per nautical mile, providing a strict physical benchmark ($\varepsilon = 1$) completely independent of our instrumental-variable assumptions. Third, to rule out the concern that Eq.~\eqref{eq:7} reflects artificial out-of-distribution queries, we evaluate every model strictly on real observed inputs and measure what share of the actual fuel change it recovers across deliberate speed shifts (both across all observations and across the discrete rpm-change events defined in Section~\ref{sec:method_events}): near-100\% recovery on real inputs would show that flat counterfactual responses were merely extrapolation artifacts, whereas persistent under-recovery would show that the models under-respond even without extrapolation. Finally, to separate operational confounding in the data from LightGBM tree regularization, we run the exact same pipeline on two synthetic datasets: one where fuel is generated directly from recorded speed and one where fuel follows the rpm-driven causal graph in Figure~\ref{fig:3}b. If the algorithm itself caused the shortfall, LightGBM would under-respond on both synthetic datasets; recovering near-100\% under direct speed generation while collapsing under the rpm-driven graph would point to operational confounding rather than the algorithm.

\section{Results}
\label{sec:results}

This section presents our empirical findings following the methodology in Section~\ref{sec:method}. Section~\ref{sec:res_panel} reports our panel-based fleet-wide speed--fuel elasticity estimates and cluster-robust inference (Section~\ref{sec:method_panel}). Section~\ref{sec:res_events} estimates the speed--fuel elasticity from 1,421 discrete engine-rpm changes (Section~\ref{sec:method_events}). Section~\ref{sec:res_validity} tests whether that elasticity is robust to crew behavioral reactions, nonlinear weather, alternative sensor records, and hidden bias (Section~\ref{sec:method_validity}). Section~\ref{sec:res_bias} evaluates the regression-bias decomposition in Eq.~\eqref{eq:3} across aggregation horizons and speed sensors (Section 4.4.4). Section~\ref{sec:res_ml} audits the speed--fuel elasticity implied by the five data-driven fuel models in Table~\ref{tab:6} (Section~\ref{sec:method_ml}), and Section~\ref{sec:res_hetero} documents how the elasticity varies across vessels and operating conditions.

\subsection{Fleet-wide speed--fuel elasticity estimates}
\label{sec:res_panel}

Table~\ref{tab:7} summarizes our fleet-wide speed--fuel elasticity estimates across the baseline panel estimator and the three complementary specifications defined in Section~\ref{sec:method_panel}. Across all 157,471 three-hour open-sea observations and 21 vessels, the baseline decision elasticity (Eq. 4) is $\hat{\varepsilon} = 2.560$ (95\% CI: 2.425--2.688), nearly double the direct regression slope on recorded speed ($\hat{\beta} = 1.343$, 95\% CI: 1.090--1.578). Underlying this ratio, a 1\% intentional increase in engine rpm raises main-engine fuel flow rate by $\hat{\theta} = 2.746\%$ (95\% CI: 2.682--2.808) and vessel speed over ground by $\hat{\pi} = 1.073\%$ (95\% CI: 1.035--1.111). The first-stage $F$-statistic is 3,687, far exceeding the conventional weak-instrument threshold of 10 and confirming that engine rpm is a strong instrument for vessel speed.

\begin{table}[htbp]
\centering
\caption{Fleet-wide panel speed--fuel elasticity estimates across the baseline and three complementary specifications (GPS speed over ground).}
\label{tab:7}
\renewcommand{\arraystretch}{1.18}
\setlength{\tabcolsep}{3.8pt}
{\footnotesize
\begin{tabularx}{\textwidth}{>{\raggedright\arraybackslash}X >{\raggedleft\arraybackslash}p{0.95cm} >{\raggedleft\arraybackslash}p{0.95cm} >{\centering\arraybackslash}p{2.25cm} >{\raggedleft\arraybackslash}p{1.15cm} >{\centering\arraybackslash}p{2.25cm} >{\raggedleft\arraybackslash}p{2.30cm}}
\toprule
\textbf{Specification} & \textbf{Fuel $\hat{\theta}$} & \textbf{Speed $\hat{\pi}$} & \textbf{IV elasticity $\hat{\varepsilon}$ [95\% CI]} & \textbf{First-stage $F$} & \textbf{Direct regression $\hat{\beta}$ [95\% CI]} & \textbf{Observations (vessels)} \\
\midrule
Baseline: all within-vessel rpm variation (Eq. 4) & 2.746 & 1.073 & 2.560 [2.425, 2.688] & 3,687 & 1.343 [1.090, 1.578] & 157,471 (21) \\
Within-leg rpm variation & 2.685 & 1.144 & 2.346 [2.149, 2.493] & 1,151 & 0.889 [0.639, 1.112] & 157,471 (21) \\
Across-leg rpm variation & 2.825 & 0.995 & 2.839 [2.645, 3.011] & 2,231 & 2.043 [1.680, 2.397] & 745 (21) \\
Excluding same-day rpm variation & 2.709 & 1.005 & 2.695 [2.502, 2.882] & 2,079 & 1.347 [1.091, 1.583] & 157,291 (21) \\
\bottomrule
\end{tabularx}
}
\vspace{3pt}
\parbox{\textwidth}{\scriptsize\raggedright \textit{Notes:} All specifications include the nine observed weather and loading controls in Table~\ref{tab:3} and vessel dummy intercepts (replaced by voyage-leg dummy intercepts in row 2). Row 3 averages each long voyage leg ($\ge 40$ three-hour observations, or $\ge 5$ days at sea) to one observation; row 4 instruments speed with each vessel's mean rpm on all other days of the same leg (excluding 92 single-day legs, or 180 windows, with no other-day observations). Confidence intervals are 95\% wild restricted efficient (WRE) bootstrap intervals clustered at the vessel level (Webb six-point weights, 9,999 replications). Conservative baseline checks yield 95\% CIs of [2.429, 2.690] under vessel jackknife CV3 ($G = 21$) and [2.440, 2.723] across six vessel design families ($G = 6$), versus [1.096, 1.590] and [0.785, 1.805] for direct regression. Direct regression $\hat{\beta}$ fits $\log F$ directly on recorded $\log V$ with the same controls and dummy intercepts.}
\end{table}

Across the three complementary specifications in Table~\ref{tab:7} (Section~\ref{sec:method_panel}), the decision elasticity stays well above direct speed regression, but its size depends on which rpm variation is used. Using within-leg rpm variation alone yields 2.346 (95\% CI: 2.149--2.493; $F = 1,151$), whereas using across-leg rpm variation alone yields 2.839 (95\% CI: 2.645--3.011; $F = 2,231$). These two intervals do not overlap. The gap may reflect slow-moving differences across legs or short-term reactions within legs, which our data cannot separate. Excluding same-day rpm variation yields 2.695 ($F = 2,079$), which gives no sign that same-day rpm reactions inflate the baseline, although reactions to weather lasting more than one day remain in the other-days average. Across all four specifications, the engine-rpm IV elasticity lies within 2.35--2.84 and exceeds direct speed regression, whose slope swings widely from 0.889 to 2.043 across the same samples (decomposed in Section~\ref{sec:res_bias}).

Conservative inference checks confirm that this statistical precision is not driven by any single vessel or by sister-ship correlation (Table~\ref{tab:7} notes; full diagnostics in Table~\ref{tab:A1}, Appendix~\ref{app:a}). Under the leave-one-vessel-out jackknife (CV3), the baseline 95\% confidence interval is virtually unchanged at 2.429--2.690. Grouping vessels into six design families widens the interval only modestly to 2.440--2.723, keeping the decision elasticity well separated from direct speed regression (0.785--1.805 under the same grouping).

\subsection{Speed--fuel elasticity from discrete engine-rpm changes}
\label{sec:res_events}

Applying the discrete event design in Section~\ref{sec:method_events} (comparing steady pre- and post-change observations 6 hours apart, omitting the transition period) to the 4.5-year fleet record captures 1,421 open-sea engine-rpm changes across 500 voyage legs and 20 vessels (661 speedups and 760 slowdowns; median absolute rpm step 5.75\%). Across all 1,421 events, Eq.~\eqref{eq:5} yields a decision elasticity of $\hat{\varepsilon}_{\Delta} = 2.741$ (95\% CI: 2.656--2.860), reinforcing the 2.560 panel baseline with a fuel response of $\hat{\theta}_{\Delta} = 2.768$, a speed response of $\hat{\pi}_{\Delta} = 1.010$, and a first-stage $F$-statistic of 4,112.

\begin{figure}[htbp]
\centering
\includegraphics[width=0.96\textwidth,height=0.68\textheight,keepaspectratio]{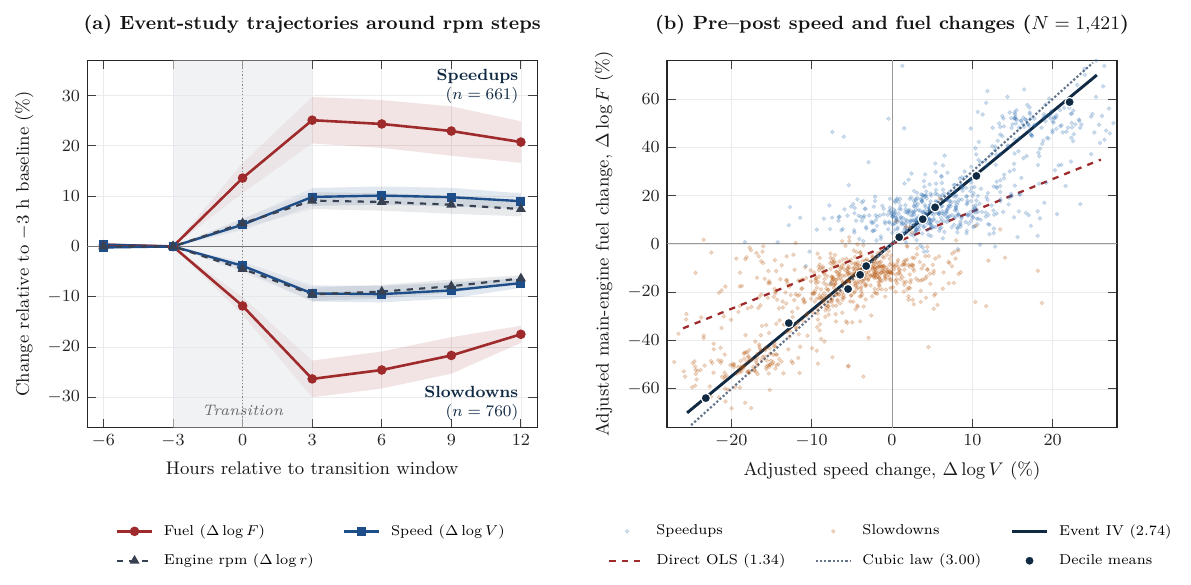}
\caption{Speed--fuel elasticity from 1,421 discrete engine-rpm changes (6-hour pre--post gap, Eq. 5). (a) Mean trajectories of engine rpm, recorded speed, and main-engine fuel from $-6$ h to $+12$ h relative to the $-3$ h baseline for speedup ($n = 661$) and slowdown ($n = 760$) events (shaded bands show 95\% confidence intervals). (b) Adjusted pre--post changes in speed and fuel across all 1,421 events with ten quantile bin means by rpm step, fitted event IV slope (2.74), direct regression slope (1.34), and cubic-law reference (3.00). Changes in both panels are log differences multiplied by 100.}
\label{fig:4}
\end{figure}

Figure~\ref{fig:4}a confirms that neither speed nor fuel was drifting before the engine-order change in either direction. From $-6$ to $-3$ hours, engine rpm, speed, and fuel stay flat at 0\%, whereas further back rpm itself still varied. Net of rpm, weather, loading, and vessel, speed and fuel residuals are indistinguishable from zero back to $-12$ hours. All three series shift only across the transition at hour 0. In speedup events, speed rises by 9.8 log points ($100 \times \Delta \log V$) and fuel by 25.1 log points ($+10.3\%$ and $+28.5\%$) by $+3$ hours; in slowdown events, speed falls by 9.3 log points and fuel by 26.3 log points ($-8.9\%$ and $-23.1\%$), and part of the change fades by $+12$ hours as rpm itself partly returns (fuel is then 20.8 log points higher and 17.5 log points lower, respectively). In Figure~\ref{fig:4}b, ten quantile bin means align tightly along the 2.74 IV slope from roughly $-23$ to $+22$ log points of speed change, well above the 1.34 direct regression slope. Estimating Eq.~\eqref{eq:5} separately by direction yields a speedup elasticity of 2.659 (95\% CI: 2.513--2.739) and a slowdown elasticity of 2.803 (95\% CI: 2.663--2.965), an insignificant difference of $-0.144$ ($p = 0.250$; Figure~\ref{fig:4}b). Together, Figure~\ref{fig:4} shows no pre-change drift that would point to reverse causality from weather-driven speed changes, and the speedup and slowdown elasticities are not statistically distinguishable.

This 2.741 elasticity is stable across event definitions that require steady rpm before and after the change (Appendix~\ref{app:b}). The estimate stays within 2.72--2.80 across alternative step thresholds (2\% and 5\%), wider pre--post gaps (9 and 12 hours), events with flat rpm for an extra 6 hours before and after (766 events), and events with minimal weather change (242 events). Dropping the steadiness requirement, which admits pairs whose rpm is still changing within the windows, lowers it to 2.329 (95\% CI: 2.122--2.494; 3,662 events). On the 7,009 steady placebo pairs with rpm changes below 0.5\%, Eq.~\eqref{eq:5} collapses to 0.923 (95\% CI: 0.307--1.884, $F = 16$). The steep 2.741 response thus arises specifically from deliberate engine-order changes rather than ambient 6-hour fluctuations, and these validated 1,421 real-world speed changes serve as the observed-input benchmark for auditing data-driven fuel models in Section~\ref{sec:res_ml}.

\subsection{Validity of engine rpm as an instrument and sensitivity to hidden bias}
\label{sec:res_validity}

The behavioral and control-stability checks defined in Section~\ref{sec:method_validity} find no evidence that reactive crew behavior or omitted weather and hull controls drive our baseline estimate. First, in the directional lead-lag regressions, a 1\% increase in engine rpm raises vessel speed by $+0.994\%$ within one hour, whereas a 1\% unexplained speed shortfall is followed by an rpm adjustment of at most $+0.014\%$ over horizons from one hour to the next day (negligible relative to the roughly $+0.99\%$ needed for full delay recovery; Appendix~\ref{app:b}). Second, in within-leg weather regressions, a 1 m rise in significant wave height cuts speed by $-3.68\%$ and raises fuel flow by $+1.99\%$, yet leaves engine rpm virtually unchanged at $+0.03\%$ (with similarly negligible responses to head waves, head winds, and currents). Third, in Panel A of Table~\ref{tab:8}, omitting loading controls yields 3.535 with vessel dummy intercepts alone because ballast and laden voyages differ systematically in both hull displacement and operating rpm. Once draft and trim enter, the IV elasticity drops immediately to 2.570 and stays within a tight 2.56--2.60 band as baseline weather, expanded nonlinear weather terms, hull and propeller cleaning logs (shifting log-covered windows by only 0.027 across 20 vessels), and cross-fitted DML-IV weather controls ($F = 3,919$) are added. Over the same progression, direct speed regression drifts continuously from 0.401 to 1.406.

\begin{table}[htbp]
\centering
\caption{Robustness of the speed--fuel elasticity across control sets and nonlinear weather (Panel A), alternative speed measures (Panel B), and shaft-power and noon-report records (Panel C).}
\label{tab:8}
\renewcommand{\arraystretch}{1.18}
\setlength{\tabcolsep}{3.8pt}
{\footnotesize
\begin{tabularx}{\textwidth}{>{\raggedright\arraybackslash}X >{\centering\arraybackslash}p{2.85cm} >{\centering\arraybackslash}p{2.85cm} >{\raggedleft\arraybackslash}p{2.30cm}}
\toprule
\textbf{Specification} & \textbf{IV elasticity $\hat{\varepsilon}$ [95\% CI]} & \textbf{Direct regression $\hat{\beta}$ [95\% CI]} & \textbf{Observations (vessels)} \\
\midrule
\multicolumn{4}{@{}l}{\textbf{Panel A: Control sets and nonlinear weather}} \\
Vessel dummy intercepts only (no controls) & 3.535 [2.949, 4.110] & 0.401 [0.201, 0.601] & 157,471 (21) \\
+ Loading (draft and trim) & 2.570 [2.369, 2.738] & 0.777 [0.565, 0.987] & 157,471 (21) \\
+ Baseline weather (7 terms, Eq. 4) & 2.560 [2.425, 2.688] & 1.343 [1.090, 1.578] & 157,471 (21) \\
+ Expanded weather (squares, interactions, wave period) & 2.567 [2.432, 2.699] & 1.406 [1.155, 1.639] & 157,471 (21) \\
+ Days since hull and propeller cleaning & 2.557 [2.418, 2.687] & --- & 157,471 (21) \\
Nonlinear weather controls (DML-IV, LightGBM) & 2.597 [2.473, 2.720] & --- & 157,471 (21) \\
\addlinespace[4pt]
\multicolumn{4}{@{}l}{\textbf{Panel B: Alternative speed measures}} \\
Estimated speed through water ($V_{\text{STW}}$) & 2.559 [2.426, 2.686] & 1.358 [1.111, 1.587] & 157,471 (21) \\
Onboard speed log ($V_{\text{log}}$) & 2.525 [2.309, 2.731] & 1.168 [0.827, 1.514] & 157,309 (21) \\
\addlinespace[4pt]
\multicolumn{4}{@{}l}{\textbf{Panel C: Shaft-power and noon-report records}} \\
Shaft power from torque meters (kW) & 2.550 [2.253, 2.668] & 1.318 [0.813, 1.601] & 44,571 (8) \\
Manual daily noon reports (vessel-days) & 2.636 [2.430, 2.840] & 1.266 [1.063, 1.466] & 4,924 (7) \\
\bottomrule
\end{tabularx}
}
\vspace{3pt}
\parbox{\textwidth}{\scriptsize\raggedright \textit{Notes:} All logger specifications (Panels A--B and Panel C shaft power) report 95\% wild restricted efficient (WRE) bootstrap confidence intervals clustered at the vessel level (9,999 replications); manual daily noon reports in Panel C report WRE bootstrap intervals clustered across 246 voyage legs for 7 vessels. In Panel A, DML-IV cross-fits gradient-boosted trees on weather terms across voyage-leg folds while controlling linearly for vessel dummy intercepts, draft, and trim. In Panel C, shaft power replaces main-engine fuel flow with log shaft power (kW) from independent torque meters. Blank cells (---) indicate IV-only robustness specifications.}
\end{table}

Panels B and C of Table~\ref{tab:8} show that this elasticity changes little under alternative speed measures and other onboard records. In Panel B, replacing GPS ground speed with modeled-current speed through water ($V_{\text{STW}}$) or the onboard speed log ($V_{\text{log}}$) keeps the IV elasticity at 2.53--2.56, roughly double the corresponding direct regressions (1.17--1.36). In Panel C, independent shaft-power torque meters across 8 vessels yield 2.550 (closely matching the 2.445 fuel elasticity on the same 8 vessels), indicating that the response is not produced by flowmeter errors, while manual daily noon reports across 7 vessels show the same separation (2.636 versus 1.266; $F = 1,260$). Because noon reports record the same instruments once a day, they show that the form of the data does not drive the result, but they are not independent evidence. Once draft and trim are controlled for, every IV estimate in Table~\ref{tab:8} lies between 2.525 and 2.636.

Applying the Eq.~\eqref{eq:6} sensitivity bounds to the baseline first-stage speed response ($\hat{\pi} = 1.073$) confirms that reversing our main conclusion would require implausibly large unobserved bias. Lifting the fleet estimate from 2.560 to the cubic-law benchmark (3.0) requires a modest positive bias of $+11.6\%$ of $\hat{\pi}$ using the pure sea-resistance slope ($\kappa' = -0.779$ from speed-log IV in Section~\ref{sec:res_bias}) or $+13.1\%$ using the unadjusted fixed-rpm slope ($\kappa = -0.362$), so our data do not rule out an underlying calm-water exponent near 3.0. Conversely, lowering the elasticity to 2.0 requires a negative bias of $-20.1\%$ to $-28.0\%$ of $\hat{\pi}$ across the sea-resistance and current channels. Pushing the estimate down to the direct regression slope (1.343) requires an extreme bias of $-57.3\%$ to $-90.6\%$, and reaching the fuel-per-mile savings boundary ($\varepsilon = 1.0$) requires at least $-87.7\%$. The conclusion that direct speed regressions severely underestimate the causal speed--fuel elasticity therefore remains robust even under substantial unobserved confounding.

\subsection{Why direct speed regressions underestimate the speed--fuel elasticity}
\label{sec:res_bias}

\begin{figure}[htbp]
\centering
\includegraphics[width=0.96\textwidth,height=0.68\textheight,keepaspectratio]{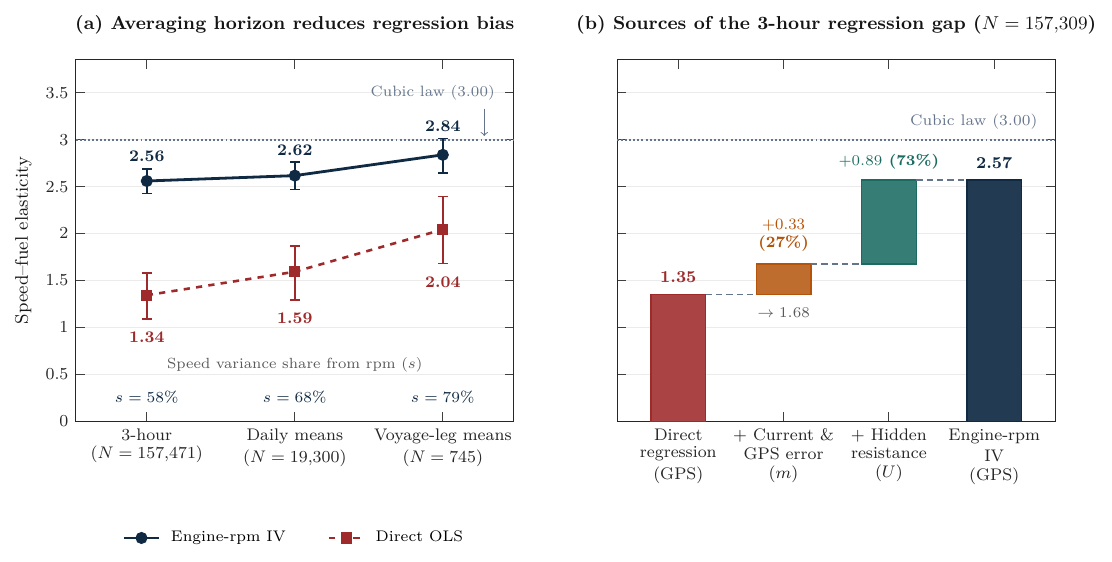}
\caption{Empirical tests of the regression-bias decomposition in Eq.~\eqref{eq:3}. (a) Engine-rpm IV elasticity versus direct speed regression across 3-hour, daily, and voyage-leg averages (error bars show 95\% WRE bootstrap confidence intervals; bottom labels show the share $s$ of adjusted speed variance driven by engine rpm). (b) Decomposition of the 3-hour gap between direct speed regression (1.35) and engine-rpm IV (2.57) across the 157,309 windows carrying both GPS and speed-log records, separating current and GPS measurement errors ($m$) from unobserved sea and hull resistance ($U$).}
\label{fig:5}
\end{figure}

Evaluating Eq.~\eqref{eq:3} across the 3-hour, daily, and voyage-leg averaging periods defined in Section 4.4.4 confirms that direct speed regression is a sample-dependent mixture rather than a fixed physical constant (Figure~\ref{fig:5}a). Moving from 3-hour to daily and voyage-leg averaging periods raises the rpm share of adjusted speed variance ($s$) from 58\% to 68\% and 79\%. As deliberate rpm variation dominates, the direct regression slope climbs steeply from 1.343 to 1.593 and 2.043, whereas the engine-rpm IV elasticity changes much less, from 2.560 to 2.617 and 2.839. Simultaneously, averaging out short-term speed noise exposes the negative fixed-rpm resistance slope ($\kappa$) much more sharply, deepening it from $-0.362$ to $-0.559$ and $-1.017$. These shifts explain why prior observational studies report sharply different speed--fuel slopes depending on whether they analyze high-frequency sensor windows, daily noon reports, or voyage-level averages.

Applying the dual-sensor speed-log IV from Section 4.4.4 across the 157,309 windows carrying both GPS ($V$) and speed-log ($V_{\text{log}}$) records shows that unobserved resistance, rather than speed measurement error, accounts for most of this bias (Figure~\ref{fig:5}b). Stripping out current and GPS measurement errors ($m$) alone raises the 3-hour direct regression slope only modestly, from 1.351 to 1.677 (95\% CI: 1.414--1.921; reverse direction 1.666), closing just 27\% of the gap to the engine-rpm IV elasticity (2.569). The remaining 73\% stems from unobserved hydrodynamic resistance ($U$), which likewise deepens the fixed-rpm slope from $-0.365$ to the pure sea-resistance slope $\kappa' = -0.779$ used in Eq.~\eqref{eq:6}. Even perfect speed sensors or ocean-current forecasts would therefore leave nearly three-quarters of direct-regression bias unresolved.

\subsection{Speed--fuel elasticity implied by data-driven fuel models}
\label{sec:res_ml}

\begin{figure}[htbp]
\centering
\includegraphics[width=0.96\textwidth,height=0.68\textheight,keepaspectratio]{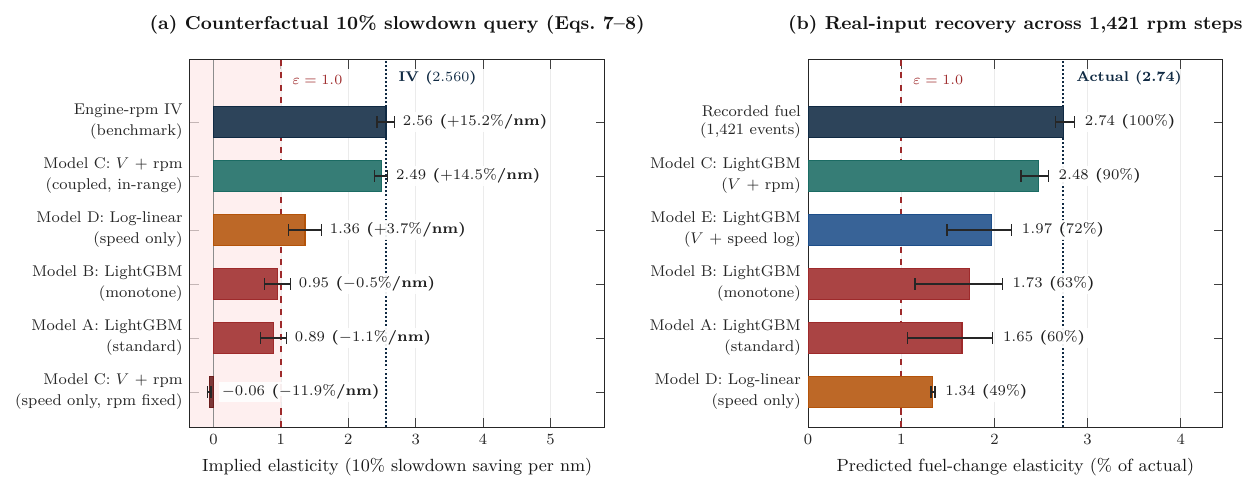}
\caption{Audit of data-driven fuel consumption models on real fleet data. (a) Implied speed--fuel elasticity and main-engine fuel saving per nautical mile under a 10\% slowdown query (Eqs. 7--8; shaded region below $\varepsilon = 1.0$ denotes predicted fuel increases per mile). (b) Model-predicted fuel-change elasticity using real observed inputs across the 1,421 discrete engine-rpm change events (share of actual 2.74 event response in parentheses; error bars show 95\% vessel-clustered confidence intervals).}
\label{fig:6}
\end{figure}

Evaluating the five data-driven fuel models from Section~\ref{sec:method_ml} reveals a sharp disconnect between predictive accuracy and causal validity (Table~\ref{tab:9} and Figure~\ref{fig:6}a). Standard gradient-boosted trees (Model A) achieve strong out-of-fold accuracy ($R^2 = 0.787$, MAPE 10.55\%), yet return an implied elasticity of only 0.892 (95\% CI: 0.699--1.085, holding the fitted model fixed) under a 10\% slowdown (0.945 within each vessel's observed speed range; 0.910 for a 5\% slowdown and 0.998 for a 10\% speedup). This slope is far below the 2.560 IV benchmark and statistically indistinguishable from the $\varepsilon = 1$ boundary at which slowing down saves no fuel per nautical mile. At the point estimate, Model A predicts that a 10\% slowdown raises main-engine fuel burn per nautical mile by 1.1\% rather than cutting it by the 15.2\% implied by our IV benchmark (12.5\% including auxiliary engines, or 23.6\% per day). Imposing a monotonic speed constraint (Model B) gives 0.951 (95\% CI: 0.756--1.145; 1.011 within the observed range) and leaves predicted per-mile savings near zero, and log-linear regression (Model D) predicts only $+3.7\%$ per mile, understating actual savings more than fourfold (Table~\ref{tab:9}). Adding engine rpm (Model C) lifts predictive accuracy dramatically ($R^2 = 0.970$, MAPE 3.65\%), but perturbing speed while holding rpm fixed flips the implied elasticity negative ($-0.065$), tracing the fixed-rpm resistance slope $\kappa$ and predicting 11.9\% higher fuel burn per mile. Only when rpm is shifted jointly with speed via $k^{1/\hat{\pi}}$ does Model C recover 2.487 within each vessel's observed range ($+14.5\%$ saving per mile; 2.088 across all windows due to tree boundary clipping, as 40.3\% remain in-range).

\begin{table}[htbp]
\centering
\caption{Predictive accuracy, counterfactual 10\% slowdown response (Eqs. 7--8), and real-input recovery across the five data-driven fuel consumption models (Table~\ref{tab:6}).}
\label{tab:9}
\renewcommand{\arraystretch}{1.18}
\setlength{\tabcolsep}{3.8pt}
{\footnotesize
\begin{tabularx}{\textwidth}{>{\raggedright\arraybackslash}X >{\centering\arraybackslash}p{1.95cm} >{\raggedleft\arraybackslash}p{1.15cm} >{\centering\arraybackslash}p{2.3cm} >{\centering\arraybackslash}p{2.0cm} >{\centering\arraybackslash}p{2.1cm}}
\toprule
\textbf{Model (perturbation)} & \textbf{Out-of-fold $R^2$ (within-vessel)} & \textbf{MAPE (\%)} & \textbf{10\% slowdown $\hat{\varepsilon}_{\text{implied}}$ (in-range)} & \textbf{Main-engine saving per nm (\%)} & \textbf{Event recovery, 1,421 steps (\% actual)} \\
\midrule
Model A: LightGBM (speed only) & 0.787 (0.528) & 10.55 & 0.892 (0.945) & $-1.1$ ($-0.6$) & 1.653 (60.3\%) \\
Model B: LightGBM, monotone (speed only) & 0.790 (0.534) & 10.51 & 0.951 (1.011) & $-0.5$ ($+0.1$) & 1.734 (63.3\%) \\
Model C: LightGBM, $V$ + rpm (speed only) & 0.970 (0.932) & 3.65 & $-0.065$ ($-0.071$) & $-11.9$ ($-11.9$) & --- \\
Model C: LightGBM, $V$ + rpm (coupled $V$ \& rpm) & 0.970 (0.932) & 3.65 & 2.088 (2.487) & $+10.8$ ($+14.5$) & 2.475 (90.3\%) \\
Model D: Log-linear regression (speed only) & 0.777 (0.506) & 10.96 & 1.355 (1.355) & $+3.7$ ($+3.7$) & 1.336 (48.7\%) \\
Model E: LightGBM, $V$ + speed log & 0.816 (0.591) & 9.76 & --- & --- & 1.967 (71.7\%) \\
Benchmark: Engine-rpm IV / actual events & --- & --- & 2.560 & $+15.2$ & 2.741 (100.0\%) \\
\bottomrule
\end{tabularx}
}
\vspace{3pt}
\parbox{\textwidth}{\scriptsize\raggedright \textit{Notes:} All models are trained via five-fold cross-validation grouped by voyage leg on 157,471 three-hour windows (Table~\ref{tab:6}). Main-engine fuel saving per nautical mile for a 10\% slowdown ($k = 0.90$) follows Eq.~\eqref{eq:8}, $1 - 0.90^{\varepsilon - 1}$, where negative values indicate higher predicted fuel burn per mile. Parentheses in the counterfactual columns restrict to windows whose shifted inputs stay within each vessel's observed range (81.3\% for speed-only queries; 40.3\% for Model C coupled queries). Event recovery reports each model's predicted fuel-change elasticity on real observed inputs across the 1,421 discrete rpm-change events (Section~\ref{sec:res_events}); Model E takes two correlated speed sensors and is therefore evaluated strictly on real observed inputs.}
\end{table}

Evaluating the same models strictly on real observed inputs across the 1,421 discrete rpm-change events shows that the shortfall does not depend on out-of-distribution extrapolation (Table~\ref{tab:9} and Figure~\ref{fig:6}b). Against the actual 2.741 event elasticity, speed-only models capture only 48.7\%--63.3\% of the recorded fuel change (Models D, A, and B; median single-event recovery 40.0\% for Model A). Adding the onboard speed log as a second speed sensor (Model E, $R^2 = 0.816$) lifts recovery only to 71.7\%, reinforcing Section~\ref{sec:res_bias}'s result that removing speed measurement error still leaves most unobserved resistance bias intact. The same shortfall holds across all 157,471 windows (51.6\%--64.5\% for Models D, A, B, and E versus 94.6\% for Model C). By contrast, because Model C receives the observed rpm step together with speed, it recovers 90.3\% of the recorded event response (median 94.1\%). Finally, the two-dataset synthetic diagnostic points to operational confounding rather than LightGBM regularization as the source of this failure: Model A recovers 97.2\% of the true fuel change when speed directly drives fuel, but drops to 64.5\% (and 38--43\% on moderate 3--10\% steps) under the rpm-driven causal graph of Figure~\ref{fig:3}b (Appendix~\ref{app:b}).

\subsection{Speed--fuel elasticity across vessels and operating conditions}
\label{sec:res_hetero}

\begin{figure}[htbp]
\centering
\includegraphics[width=0.96\textwidth,height=0.68\textheight,keepaspectratio]{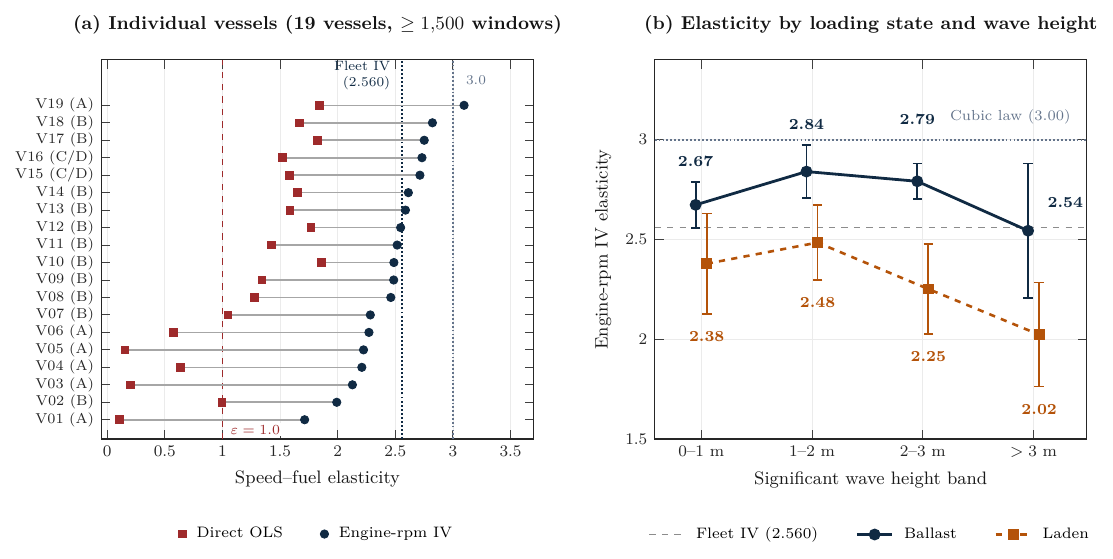}
\caption{Heterogeneity of the speed--fuel elasticity across vessels, loading states, and sea states. (a) Individual-vessel engine-rpm IV versus direct speed regression estimates across the 19 vessels with at least 1,500 three-hour windows (anonymized vessel ranks and classes matching Table~\ref{tab:2}). (b) Engine-rpm IV elasticity across significant wave-height bands split by ballast and laden states (error bars show 95\% confidence intervals; fleet-wide ballast versus laden is 2.76 versus 2.28 with $p < 0.001$ and moderate versus heavy seas is 2.65 versus 2.22 with $p = 0.002$ under vessel CV3 jackknife tests).}
\label{fig:7}
\end{figure}

Applying Eq.~\eqref{eq:4} individually to the 19 vessels with at least 1,500 three-hour windows confirms that the fleet-wide gap is not driven by a few atypical ships or a single year (Figure~\ref{fig:7}a). The engine-rpm IV elasticity exceeds direct speed regression on every single vessel (19 of 19), with a vessel median of 2.49 (range 1.71--3.10) versus 1.42 (range 0.11--1.86) for direct regression. Pooling by anonymized vessel class and calendar year shows the same consistency: IV stays at 2.56 in Class A, 2.52 in Class B, and 2.71--2.73 in Classes C and D, and remains within 2.33--2.67 across all five calendar years (2021--2025), whereas direct speed regression stays within 1.22--1.48 each year.

Across operating conditions, the decision elasticity varies with vessel loading and sea state (Figure~\ref{fig:7}b). Fleet-wide, ballast voyages exhibit a significantly higher elasticity than laden voyages at 2.760 (95\% CI: 2.670--2.854) versus 2.278 (95\% CI: 2.050--2.480), a gap of $+0.482$ (vessel CV3 jackknife $p < 0.001$; six design families $p = 0.021$). Likewise, moderate seas (wave height $\le 3$ m and head-wave component $\le 2$ m) yield 2.655 (95\% CI: 2.506--2.792) versus 2.218 (95\% CI: 1.968--2.434) in heavy seas (difference $+0.437$, $p = 0.0016$; six design families $p = 0.016$). The two differences are not equally secure. If an unobserved confounder were as strong as all observed weather controls combined, the ballast--laden gap would remain (2.699 versus 2.318), whereas the moderate--heavy gap would disappear (2.588 versus 2.580) and the gap for heavy head seas would narrow (2.588 versus 2.295), so we do not treat the sea-state difference as established. Within heavy seas, the lower elasticity appears only in head seas (1.923; 95\% CI: 1.675--2.124), whereas heavy abeam or following seas remain at 2.808 (95\% CI: 2.495--3.112). Across wave bands in Figure~\ref{fig:7}b, laden elasticity is 2.38--2.48 in waves up to 2 m, 2.25 at 2--3 m, and 2.02 above 3 m, whereas ballast stays near 2.67--2.84 up to 3 m before easing to 2.54 above 3 m. These differences arise mainly in the denominator ($\hat{\pi}$) rather than fuel response ($\hat{\theta}$): while fuel per 1\% rpm stays near 2.63--2.84 across all states, speed sensitivity to rpm is higher in laden than in ballast voyages (1.181 versus 1.017) and in heavy head seas than in moderate seas (1.384 versus 1.037), lowering the ratio $\theta / \pi$.

Finally, comparing speed-band regressions against rpm splits clarifies why prior observational studies report sharply lower elasticities at slow speeds. Slicing our panel by recorded speed reproduces the familiar upward curve, climbing from 0.622 below 10 kn to 1.342 at 10--12 kn and 1.930 at 12--14 kn (1.780 above 14 kn). However, running the exact same speed-band regression on simulated data generated with a strictly constant elasticity closely reproduces this curve (0.501, 1.432, 1.892, and 1.744; Appendix~\ref{app:b}), showing that selection alone, with storm-slowed windows concentrating in the lowest speed band, can produce the apparent low-speed flattening. Splitting instead by engine rpm (above versus below each vessel's mean) yields no fleet-wide difference (2.602 below versus 2.503 above, difference $-0.099$), with steeper high-rpm slopes emerging only within ballast voyages (2.525 versus 3.131) or within individual voyage legs (2.089 versus 2.934). Together, Section~\ref{sec:res_hetero} shows that the causal elasticity exceeds direct regression across vessels and years, differs between ballast and laden voyages through $\pi$, and does not collapse at low engine settings when operations are split by rpm instead of recorded speed.

\section{Discussion}
\label{sec:discussion}

\subsection{Explaining conflicting speed--fuel elasticities across prior studies}
\label{sec:disc_reconcile}

Prior empirical studies report sharply conflicting speed--fuel elasticities from operational logs. Voyage-leg regressions on container ships yield near-cubic OLS slopes of 2.71--3.31 \citep{wang2012sailing}, whereas daily noon-report regressions on tankers and bulk carriers drop to 1.84--1.98 \citep{adland2018energy, adland2020optimal} or lower. Our own fleet reproduces this exact pattern when we change the averaging horizon in Section~\ref{sec:res_bias}. Without engine-rpm IV, shorter averaging windows produce much flatter direct regression slopes, whereas longer averaging periods pull direct regression steeply upward. By contrast, the engine-rpm IV elasticity changes much less across averaging horizons (2.56 to 2.84, against 1.34 to 2.04 for direct regression). Our bias decomposition in Eq.~\eqref{eq:3} explains why this happens. Direct regression on recorded speed mixes steep fuel changes from intentional speed adjustments with flat or negative slopes from weather, hull fouling, and speed errors. When intentional speed variation dominates relative to noise, as in container-ship voyage legs with wide schedule-driven speed swings or long-horizon averages that cancel out short-term disturbances, direct regression stays closer to the true physical elasticity. When deliberate speed ranges are narrower and daily weather, fouling, and reporting noise are large, as in short sensor windows or daily tanker and bulker noon reports, the estimated slope flattens sharply. High predictive $R^2$ does not protect against this downward bias, overturning the assumption that strong overall fit makes noon-report weather and measurement error negligible \citep{adland2020optimal}.

Our results also suggest why prior studies report collapsing elasticities at low sailing speeds. Piecewise speed-band regressions on noon reports find slopes below 1.0 in the lowest speed bands: 0.11 for Aframax and 0.76 for Suezmax tankers in the fuel regressions of \citet{adland2020optimal}, and as low as 0.23--0.63 in the laden speed--power regressions of \citet{berthelsen2021prediction}. As shown in Section~\ref{sec:res_hetero}, data simulated from our sensor panel with a strictly constant elasticity show a similar low-speed collapse through weather selection alone, because storm-slowed periods concentrate in the lowest recorded speed band. The same mechanism may contribute to the low-speed slopes in noon-report studies, although we did not run the simulation on noon reports. When we split operations by engine rpm instead of recorded speed, the fleet-wide elasticity remains stable at lower engine settings (2.60 below mean rpm versus 2.50 above).

The elasticity also differs by loading state. Consistent with the direction reported by \citet{berthelsen2021prediction}, ballast voyages show a steeper causal elasticity than laden voyages (2.76 versus 2.28), extending single-vessel SHAP loading analyses \citep{handayani2025predictive} to fleet-wide causal identification. The gap arises mainly because vessel speed responds more strongly to rpm changes in laden voyages, while fuel burn per rpm change differs little (2.69 laden versus 2.81 ballast); our data do not identify the physical reason. Taken together, our multi-vessel IV framework turns the conceptual critique of \citet{psaraftis2023ship} into a testable empirical estimator and addresses the unobserved hull-fouling confounding acknowledged as a key limitation in observed-covariate causal modeling \citep{cao2026data}.

\subsection{Designing and auditing data-driven fuel models for speed decisions}
\label{sec:disc_ml}

Our audit of five data-driven fuel models highlights an essential distinction between forecasting fuel burn under observed trajectories and evaluating counterfactual speed reductions. On this same 21-vessel fleet, \citet{im2026comparative} build pre-departure forecasting models that rightly exclude engine rpm and shaft power to prevent input leakage, and observe that their partial dependence on speed rises more gently than the cubic law. They attribute this to the speed effect being shared among several correlated inputs (speed, its square and cube, estimated speed through water, and squared speed times draft), so that the partial dependence on speed alone understates it. Our audit points to a further possible reason, because the response is also flat in models with a single speed input. When a speed-only architecture is queried for a deliberate slowdown, unobserved resistance confounding and speed measurement error compress the implied elasticity to 0.89--0.95 (Models A and B). This confirms earlier warnings that predictive fit does not guarantee speed-optimization reliability \citep{du2019twophase, elmachtoub2022smart} and shows why post-hoc XAI attributions on observational models cannot validate ``what-if'' speed scenarios \citep{handayani2023navigating}. Conversely, adding engine rpm or shaft power alongside speed \citep{besikci2016artificial} boosts predictive $R^2$ to 0.97 and above \citep{gkerekos2019machine, karagiannidis2021datadriven}. When speed is queried while holding rpm fixed, however, the implied elasticity flips to $-0.065$ (Model C) because the model traces the negative fixed-rpm resistance slope $\kappa$.

Our coupled Model C check in Section~\ref{sec:res_ml} points to a clear design principle for bridging high predictive accuracy with valid operational speed decisions. When speed reductions are paired with the corresponding engine-rpm shift implied by propulsion physics, the counterfactual elasticity of Model C moves from $-0.065$ to 2.09 across all windows and from $-0.071$ to 2.49 within the observed range. Moreover, when evaluated on real observed speed and rpm inputs across actual open-sea rpm-change events, Model C recovers 90.3\% of recorded fuel changes compared with 49\%--63\% under speed-only models. Rather than omitting engine controls or placing observed speed upstream of auxiliary engine targets \citep{wang2023novel}, future operational systems should therefore anchor predictions on engine rpm as the upstream control lever, linking a speed-response model and a fuel-response model driven by rpm and forecast conditions. Because both components condition on the physical control lever rather than confounded recorded speed, unobserved sea resistance and speed noise cancel out on average just as in our IV estimator.

Before deploying any data-driven fuel model inside a voyage speed optimizer, shipping companies and software vendors should run three counterfactual checks alongside standard cross-validation. Any candidate model should first be queried for a uniform 10\% speed reduction under fixed weather and loading to verify that implied fuel savings per nautical mile exceed the physical break-even boundary ($\varepsilon > 1$) and align with an independent IV or physical benchmark. The same model should then be tested strictly on real observed inputs across historical engine-order changes to confirm that it recovers recorded fuel jumps rather than merely fitting ambient correlations. Finally, whenever a model includes engine rpm, shaft power, or propeller pitch alongside speed, software interfaces must enforce coupled perturbations through the propulsion lever and block single-variable speed queries that hold engine state fixed.

\subsection{Implications for maritime decarbonization policy}
\label{sec:disc_policy}

A causal speed--fuel elasticity of 2.56--2.74 weakens the recent skepticism toward slow steaming and carbon pricing that rests on direct noon-report regressions. Under our baseline elasticity of 2.560, a deliberate 10\% speed reduction cuts main-engine fuel burn per nautical mile by 15.2\% (12.5\% when including speed-independent auxiliary engines, and 23.6\% in daily main-engine fuel). This response is modestly below the idealized 19\% calm-water cubic benchmark, which may reflect operational wave resistance and part-load engine efficiency. It is 1.5 to 1.7 times the 8.8\%--9.8\% per-mile saving implied by the overall tanker elasticities of \citet{adland2020optimal}, and about four times the 3.5\% implied by direct regression on our own 3-hour observations. The ratio depends on the averaging period, because direct regression on our voyage-leg averages implies 10.4\%. Slow steaming and market-based carbon pricing, such as bunker levies and emissions trading schemes, therefore remain effective near-term levers for cutting shipping greenhouse gas emissions \citep{corbett2009effectiveness, lagouvardou2022impacts}.

At the same time, the heterogeneity documented in Section~\ref{sec:res_hetero} offers guidance for both fleet compliance and regulatory modeling. Because the decision elasticity is steeper in ballast voyages (2.76) than in laden voyages (2.28), the same proportional slowdown saves a larger percentage of fuel per nautical mile on ballast legs. We draw no such recommendation for sea state, because the lower elasticity in heavy seas is not established (Section~\ref{sec:res_hetero}). For regulators and policy modelers, global emissions inventories and regulatory impact assessments \citep{imo2020fourth, wang2021paradox} should avoid both unadjusted noon-report regressions that severely understate abatement potential and a single fixed cubic exponent of 3.0 across all states. Elasticities estimated separately for ballast and laden voyages would provide a better basis for evaluating bunker levies, CII compliance strategies, and decarbonization trajectories.

\subsection{Limitations and future work}
\label{sec:disc_limits}

Our findings come with several limitations that also define clear directions for future work. All 21 vessels in our sample belong to a single shipping company and use fixed-pitch propellers, covering 20 large bulk carriers and one tanker. Faster vessel types such as containerships face stronger wave resistance at high speeds and can show elasticities above 3.0 \citep{psaraftis2013speed}. Vessels with controllable-pitch propellers can change speed through blade pitch at a constant engine rpm or through rpm and pitch together \citep{coraddu2017vessels, zhou2023predicting}, so extending our approach to those ships requires modeling both controls together.

Our estimates also apply to normal open-sea cruising speeds rather than extreme low-load operation. Most of our open-sea engine-order events stay within roughly $\pm 25\%$ of normal cruising speed. At lower engine loads, engine efficiency drops: a 30\% speed reduction lowers engine load to around 40\% of rated power and raises specific fuel consumption by up to 10\% \citep{cariou2011slow}, and emission factors increase below 20\% load because combustion is less efficient \citep{imo2020fourth}. Applying our elasticity far below the observed open-sea range therefore requires caution and direct engineering verification.

The estimates also depend on where the rpm variation comes from. Within-leg variation yields 2.35 and across-leg variation 2.84, and we have not identified why they differ. The variation is concentrated in part of the fleet: the 11 Class B vessels supply 67\% of the rpm variation behind the panel estimate, and three vessels carry 57\% of the weight in the event estimate.

Two further methodological and practical steps remain open. Although our validity checks and sensitivity bounds in Section~\ref{sec:res_validity} show that overturning our conclusions would require very large hidden bias, sensor logs without direct hull-roughness measurements cannot completely rule out minor crew responses to slow hull fouling over several years. Likewise, our coupled perturbation test shows that tying speed changes to engine rpm brings slowdown predictions much closer to the causal benchmark, but building and testing a complete rpm-based voyage optimizer under real weather-forecast uncertainty and arrival deadlines \citep{du2019twophase, luo2023comparison} remains an important task for future work and live sea trials.

\section{Conclusion}
\label{sec:conclusion}

Operational speed optimization and maritime decarbonization policy depend on a causal question, namely how much fuel consumption changes when a crew deliberately lowers sailing speed. Existing regression studies and machine learning fuel models, however, rely on observational associations that mix intentional speed changes with weather slowdowns, hull fouling, and speed measurement errors. To separate causal intervention from observational prediction, this study applies a causal inference framework combining a physical causal graph (DAG), engine-rpm instrumental-variable (IV) estimation, and a quasi-experimental event analysis across 55 months of onboard sensor data from 21 fixed-pitch-propeller vessels.

Through this causal inference approach, we establish three main findings. Identifying intentional speed changes through engine rpm yields a causal speed--fuel elasticity of 2.56 in the full fleet panel and 2.74 in discrete open-sea speed-change events, nearly double the 1.34 slope from direct regression on recorded speed. This steeper causal elasticity holds consistently across vessels, water-referenced speed sensors, shaft-power torque meters, and manual noon reports, while differing between ballast and laden voyages. Tracing the gap between causal and observational estimates shows that direct speed regressions fail primarily because unobserved hull and sea resistance confounds recorded speed, with speed errors playing a secondary role. Auditing standard machine learning fuel models against this causal benchmark reveals the same failure. Speed-only models severely understate fuel savings from deliberate slowdowns, and joint speed-plus-rpm models achieve high predictive accuracy yet reverse the slowdown slope to negative unless speed and rpm are perturbed together.

These findings carry clear implications for maritime research, industry practice, and climate policy. Strong predictive accuracy on historical ship logs does not guarantee valid speed-optimization decisions, so fuel models must be evaluated with counterfactual audits rather than predictive fit alone. For policy, a steeper causal elasticity supports slow steaming and carbon pricing as effective near-term tools for reducing shipping emissions, with larger percentage savings on ballast voyages. For future voyage-optimization systems, our results point toward anchoring data-driven fuel models on engine rpm as the upstream physical control lever rather than confounded observed speed.

\section*{Acknowledgments}
This work was supported by the National Research Foundation of Korea(NRF) grant funded by the Korea government(MSIT) (RS-2026-25598654).

\section*{Data availability}
The onboard sensor logs, voyage reports, and noon reports cannot be shared publicly under the confidentiality agreement with the participating fleet operator. Analysis scripts and aggregated statistics underlying the tables and figures are available from the corresponding author upon reasonable request.

\bibliographystyle{elsarticle-harv}
\bibliography{references}

\clearpage
\appendix
\renewcommand{\thetable}{\Alph{section}\arabic{table}}
\makeatletter
\@addtoreset{table}{section}
\makeatother

\section{Econometric inference diagnostics and machine learning specifications}
\label{app:a}

\subsection{Few-cluster inference diagnostics}
\label{app:a_inference}

Because our operational panel tracks 21 vessels from a single operator, standard cluster-robust asymptotic intervals (CR1) can understate sampling uncertainty when cluster counts are moderate or when sister vessels share identical hull and engine designs \citep{mackinnon2023cluster}. Table~\ref{tab:A1} compares 95\% confidence intervals across five inference procedures for all core fleet estimates. Alongside CR1 vessel-clustered intervals, we report wild restricted efficient (WRE) bootstrap intervals using six-point Webb weights at the vessel level ($G = 21$; \citealp{roodman2019fast}), leave-one-vessel-out cluster jackknife intervals (the 2SLS analog of CV3; \citealp{mackinnon2023cluster}), and both WRE and CV3 intervals when clustering conservatively on the six sister-vessel design families sharing identical propellers and rated main engines ($G = 6$). Across all 12 specifications, CR1, WRE, and CV3 intervals at $G = 21$ agree closely. Even under the conservative six-family clustering, the baseline IV elasticity remains tightly bounded at $[2.440, 2.723]$ under WRE and $[2.396, 2.724]$ under CV3, confirming that precision is not driven by any single vessel or shared sister-ship hardware.

\begin{table}[htbp]
\centering
\caption{Few-cluster 95\% confidence intervals across core fleet specifications.}
\label{tab:A1}
\renewcommand{\arraystretch}{1.18}
\setlength{\tabcolsep}{3.0pt}
{\scriptsize
\begin{tabularx}{\textwidth}{>{\raggedright\arraybackslash}X >{\raggedleft\arraybackslash}p{1.0cm} >{\raggedleft\arraybackslash}p{1.15cm} >{\centering\arraybackslash}p{1.9cm} >{\centering\arraybackslash}p{1.9cm} >{\centering\arraybackslash}p{1.9cm} >{\centering\arraybackslash}p{1.9cm} >{\centering\arraybackslash}p{1.9cm}}
\toprule
\textbf{Specification} & \textbf{Point est.} & \textbf{$N$} & \textbf{CR1 ($G=21$)} & \textbf{WRE ($G=21$)} & \textbf{CV3 ($G=21$)} & \textbf{WRE ($G=6$)} & \textbf{CV3 ($G=6$)} \\
\midrule
Baseline IV ($\varepsilon$, 3-h) & 2.560 & 157,471 & [2.433, 2.687] & [2.425, 2.688] & [2.429, 2.690] & [2.440, 2.723] & [2.396, 2.724] \\
Reduced form ($\theta$, 3-h) & 2.746 & 157,471 & [2.686, 2.806] & [2.682, 2.808] & [2.684, 2.808] & [2.680, 2.811] & [2.653, 2.840] \\
First stage ($\pi$, 3-h) & 1.073 & 157,471 & [1.036, 1.110] & [1.035, 1.111] & [1.034, 1.111] & [1.003, 1.113] & [1.028, 1.117] \\
Direct OLS (3-h) & 1.343 & 157,471 & [1.098, 1.588] & [1.090, 1.578] & [1.096, 1.590] & [0.785, 1.805] & [0.726, 1.960] \\
Within-leg IV (3-h) & 2.346 & 157,471 & [2.188, 2.505] & [2.149, 2.493] & [2.182, 2.510] & [1.729, 2.643] & [2.002, 2.690] \\
Leave-day-out leg IV & 2.695 & 157,291 & [2.516, 2.874] & [2.502, 2.882] & [2.507, 2.882] & [2.551, 2.882] & [2.485, 2.905] \\
Daily-mean IV & 2.617 & 19,300 & [2.478, 2.756] & [2.468, 2.760] & [2.473, 2.761] & [2.481, 2.834] & [2.433, 2.802] \\
Voyage-leg-mean IV & 2.839 & 745 & [2.669, 3.008] & [2.645, 3.011] & [2.658, 3.019] & [2.589, 3.088] & [2.538, 3.139] \\
Ballast IV (3-h) & 2.760 & 76,231 & [2.672, 2.848] & [2.670, 2.854] & [2.669, 2.850] & [2.588, 3.010] & [2.605, 2.914] \\
Laden IV (3-h) & 2.278 & 81,240 & [2.075, 2.481] & [2.050, 2.480] & [2.068, 2.488] & [2.034, 2.502] & [2.057, 2.499] \\
Heavy head-sea IV (3-h) & 1.923 & 18,752 & [1.700, 2.147] & [1.675, 2.124] & [1.688, 2.158] & [1.254, 2.079] & [1.686, 2.161] \\
Engine-order events & 2.741 & 1,421 & [2.656, 2.827] & [2.656, 2.860] & [2.650, 2.833] & [2.600, 3.032] & [2.632, 2.851] \\
\bottomrule
\end{tabularx}
}
\vspace{3pt}
\parbox{\textwidth}{\scriptsize\raggedright \textit{Notes:} CR1 denotes standard cluster-robust $t$-intervals. WRE denotes wild restricted efficient 2SLS bootstrap intervals using six-point Webb weights. CV3 denotes leave-one-cluster-out jackknife intervals. Discrete engine-order events span $G = 20$ active vessels across all $G = 6$ design families.}
\end{table}

\subsection{Machine learning feature set and training protocol}
\label{app:a_ml}

All five data-driven fuel consumption models audited in Section~\ref{sec:res_ml} predict log main-engine fuel consumption per hour ($\log F$) on the common sample of 157,471 three-hour windows with complete covariates. To prevent temporal leakage across adjacent windows within the same voyage, every model is trained and evaluated using five-fold cross-validation grouped strictly by port-to-port voyage leg (\texttt{GroupKFold(5)}), ensuring that out-of-fold predictions and counterfactual queries are evaluated exclusively on unseen voyage legs. Table~\ref{tab:A2} lists the exact feature sets, hyperparameter settings, and counterfactual perturbation definitions used across Models A--E.

\begin{table}[htbp]
\centering
\caption{Feature sets, training settings, and counterfactual query definitions for Models A--E.}
\label{tab:A2}
\renewcommand{\arraystretch}{1.18}
\setlength{\tabcolsep}{3.8pt}
{\footnotesize
\begin{tabularx}{\textwidth}{>{\raggedright\arraybackslash}p{3.8cm} >{\raggedright\arraybackslash}X}
\toprule
\textbf{Component} & \textbf{Specification} \\
\midrule
Target variable & Natural logarithm of hourly main-engine fuel flow, $\log F$ (kg/h) \\
Cross-validation split & 5-fold \texttt{GroupKFold} grouped strictly by voyage leg (1,009 legs) \\
Planning features (11) & Mean draft, trim, total wave height, wave period, head wave, beam wave, wind speed, head wind, cross wind, current speed, following current \\
Vessel identifier & Encoded vessel index (\texttt{sid}, 21 vessels) for Models A--C and E \\
Model A (Speed-only GBDT) & LightGBM on \texttt{SPEED\_VG}, 11 planning features, and \texttt{sid} \\
Model B (Monotone GBDT) & Identical to Model A with non-decreasing monotonicity constraint on \texttt{SPEED\_VG} \\
Model C (Speed + rpm GBDT) & LightGBM on \texttt{SPEED\_VG}, \texttt{ME1\_RPM}, 11 planning features, and \texttt{sid} \\
Model D (Log-linear OLS) & OLS of $\log F$ on $\log V$, 11 planning features, squared wave height, and vessel intercepts \\
Model E (Dual-speed GBDT) & Identical to Model A plus water-referenced speed log (\texttt{SPEED\_LW}, complete-log subset) \\
LightGBM hyperparameters & 600 trees, learning rate 0.05, 63 leaves, min. 50 samples per leaf, row subsample 0.8 (\texttt{freq = 1}), feature fraction 0.8, deterministic seed 42 \\
Coupled Model C query & For a speed factor $k = 0.90$, perturb both $V \to kV$ and $r \to k^{1/\hat{\pi}} r$ using the fleet-wide first-stage slope $\hat{\pi} = 1.073$ \\
\bottomrule
\end{tabularx}
}
\end{table}

\section{Data cleaning rules, operational diagnostics, and supplementary robustness checks}
\label{app:b}

\subsection{Physical cleaning bounds, aggregation rules, and constant-rpm stretches}
\label{app:b_cleaning}

Table~\ref{tab:B1} summarizes every record-level validity bound, 3-hour window fault rule, and voyage-leg assignment rule applied to construct the 157,471-window analysis panel from the raw 4.46 million 10-minute sensor logs. All physical bounds sit well outside normal open-sea sensor distributions (0.1st to 99.9th percentiles across valid sea-going records are 4.4--16.4 kn for SOG, 5.1--23.0 m for draft, $-0.7$ to 5.1 m for trim, 0.05--6.6 m for significant wave height, 0.3--18.9 m/s for wind speed, and 0.01--1.6 m/s for current speed). Operator departure and arrival logs cover 152,238 of the 157,471 windows (96.7\%) across 911 recorded legs, and the remaining 3.3\% of unlogged windows are segmented using a fallback gap of 18 h or mean draft jump of 2.0 m to yield 1,009 total voyage legs.

\begin{table}[htbp]
\centering
\caption{Data cleaning bounds, window fault filters, and voyage-leg construction rules.}
\label{tab:B1}
\renewcommand{\arraystretch}{1.18}
\setlength{\tabcolsep}{3.8pt}
{\footnotesize
\begin{tabularx}{\textwidth}{>{\raggedright\arraybackslash}p{2.0cm} >{\raggedright\arraybackslash}p{2.6cm} >{\raggedright\arraybackslash}X >{\raggedright\arraybackslash}p{4.3cm}}
\toprule
\textbf{Stage} & \textbf{Rule or variable} & \textbf{Criterion applied} & \textbf{Empirical scope} \\
\midrule
10-min record & Missing sentinel & Drop values below $-9,000$ & Standard logger no-reading flag \\
10-min record & Operating rpm band & $0.60 \le r / \text{median}(r_{>20}) < 1.50$ & Separates steady sailing from maneuvering \\
10-min record & Main-engine fuel flow & $100 \le F \le 6,000$ kg/h & Removes zero-flow dropouts and spikes \\
10-min record & Speed over ground & $0.5 < V_{\text{SOG}} < 25$ kn & Validity bound only (no low-speed cutoff) \\
10-min record & Speed log (water) & $0 < V_{\text{STW}} \le 25$ kn (window $> 3$ kn) & Used for dual-sensor and STW checks \\
10-min record & Draft and trim & Fore and aft draft $> 2$ m, trim $\in [-4, 8]$ m & Removes impossible loading entries \\
10-min record & Metocean bounds & Wave $\le 15$ m, wind $\le 60$ m/s, current $\le 4$ m/s & Drops corrupted model fields \\
3-h window & Completeness & At least 15 of 18 valid 10-min records & Dampens high-frequency noise \\
3-h window & Rated-rpm fault & Drop vessel up to quarter with $> 1\%$ above rated rpm & Removes 1,116 windows on 1 vessel \\
3-h window & Fuel-signal fault & Drop $\lvert\log F - 3\log r - \text{median}\rvert > 0.5$ & Removes 1,656 windows (1,629 on 1 vessel) \\
Voyage legs & Leg segmentation & Operator departure--arrival logs (96.7\% of windows) & Unlogged 3.3\% split at $> 18$ h gap or $> 2$ m draft jump \\
\bottomrule
\end{tabularx}
}
\end{table}

Table~\ref{tab:B2} confirms that the baseline causal elasticity ($\hat{\varepsilon} = 2.560$) is highly stable across alternative cleaning thresholds, aggregation window lengths (1 h to 12 h), completeness cutoffs, removal of either sensor-fault filter, and alternative voyage-leg definitions. In contrast, direct OLS rises monotonically with aggregation window length from 1.285 (1-h windows) to 1.505 (12-h windows) as temporal averaging dilutes high-frequency speed noise.

\begin{table}[htbp]
\centering
\caption{Sensitivity of direct OLS and engine-rpm IV elasticities to sample cleaning and aggregation rules.}
\label{tab:B2}
\renewcommand{\arraystretch}{1.18}
\setlength{\tabcolsep}{3.0pt}
{\scriptsize
\begin{tabularx}{\textwidth}{>{\raggedright\arraybackslash}p{2.2cm} >{\raggedright\arraybackslash}X >{\raggedleft\arraybackslash}p{1.45cm} >{\raggedleft\arraybackslash}p{1.15cm} >{\raggedleft\arraybackslash}p{1.5cm} >{\centering\arraybackslash}p{2.2cm} >{\raggedleft\arraybackslash}p{1.15cm}}
\toprule
\textbf{Sensitivity dimension} & \textbf{Variant} & \textbf{Windows} & \textbf{Direct OLS} & \textbf{Engine-rpm IV} & \textbf{WRE 95\% CI (IV)} & \textbf{First-stage $\hat{\pi}$} \\
\midrule
Baseline & 3-h window, rpm $\ge 0.60$, $\ge 15/18$ records & 157,471 & 1.343 & 2.560 & [2.425, 2.688] & 1.073 \\
Window length & 1-h window ($\ge 5/6$ records) & 475,998 & 1.285 & 2.518 & [2.386, 2.640] & 1.087 \\
Window length & 2-h window ($\ge 10/12$ records) & 236,787 & 1.318 & 2.550 & [2.418, 2.675] & 1.076 \\
Window length & 6-h window ($\ge 30/36$ records) & 78,273 & 1.411 & 2.590 & [2.449, 2.724] & 1.061 \\
Window length & 12-h window ($\ge 60/72$ records) & 38,748 & 1.501 & 2.600 & [2.454, 2.741] & 1.057 \\
Rpm threshold & Lower cutoff $0.40 \times$ median & 158,142 & 1.415 & 2.485 & [2.366, 2.602] & 1.085 \\
Rpm threshold & Lower cutoff $0.50 \times$ median & 157,730 & 1.358 & 2.535 & [2.402, 2.661] & 1.078 \\
Rpm threshold & Higher cutoff $0.70 \times$ median & 156,598 & 1.283 & 2.594 & [2.443, 2.742] & 1.064 \\
Rpm threshold & Higher cutoff $0.80 \times$ median & 154,450 & 1.168 & 2.599 & [2.434, 2.774] & 1.064 \\
Completeness & Relaxed ($\ge 12/18$ records) & 159,882 & 1.331 & 2.523 & [2.388, 2.648] & 1.084 \\
Completeness & Strict (18/18 complete records) & 124,913 & 1.313 & 2.594 & [2.454, 2.724] & 1.062 \\
Fault filters & Omit rated-rpm fault rule & 158,506 & 1.343 & 2.556 & [2.423, 2.683] & 1.036 \\
Fault filters & Omit fuel-signal fault rule & 159,127 & 1.347 & 2.568 & [2.442, 2.688] & 1.074 \\
Voyage legs & Fallback 18-h gap / 2-m draft rule on all legs & 157,471 & 1.336 & 2.568 & [2.432, 2.697] & 1.070 \\
Voyage legs & Gap rule 6 h / 48 h (range) & 157,471 & 1.333--1.336 & 2.566--2.567 & [2.432, 2.698] & 1.070 \\
\bottomrule
\end{tabularx}
}
\vspace{3pt}
\parbox{\textwidth}{\scriptsize\raggedright \textit{Notes:} All specifications include vessel fixed effects, voyage-leg loading controls, and modeled metocean covariates. WRE 95\% CIs are vessel-clustered ($G = 21$).}
\end{table}

Fleet-wide 10-minute sensor diagnostics also confirm that the constant-rpm sailing behavior illustrated in Figure~\ref{fig:1}b is universal across all 21 vessels. Across 2.96 million sea-going 10-minute records (493,585 sailing hours), 97.5\% of consecutive 10-minute intervals exhibit an rpm change below 1\% (median absolute step 0.08\% for rpm versus 0.51\% for SOG). Defining a constant-rpm plateau as a continuous run with total rpm range $\le 2\%$, the time-weighted median plateau duration is 54.5 h, with 91.6\% of open-sea hours occurring in plateaus lasting at least 6 h, 71.0\% in plateaus lasting at least 24 h, and 41.9\% in plateaus lasting at least 72 h. Within plateaus of at least 24 h, the median standard deviation of $\log r$ is just 0.19\%, whereas the median standard deviation of $\log V_{\text{SOG}}$ is 4.13\% (median 5th--95th percentile speed swing of 1.57 kn, or 13.3\% of mean speed), accounting for 32.6\% of total within-stretch speed variance.

\subsection{Discrete event-definition sensitivity and directional lead-lag tests}
\label{app:b_events}

Table~\ref{tab:B3} evaluates the discrete open-sea engine-order event estimator from Section~\ref{sec:res_events} across alternative step thresholds, pre--post separation gaps, steadiness requirements, clean single-step filters, minimal-weather-change subsamples, directional splits (rpm increases versus decreases), and a placebo check where engine rpm changes by less than 0.5\%. Across the definitions that require steady rpm before and after the change, the event elasticity stays within 2.716--2.796 (with first-stage $F$ between 646 and 6,323). Removing the steadiness requirement mixes in transient acceleration periods and lowers the estimate to 2.329 (95\% CI: 2.122--2.494), while the placebo test with virtually no rpm change collapses to 0.923 ($F = 15.5$), confirming that the steep 2.74 response is specifically triggered by deliberate engine-order changes. Separating rpm increases ($N = 661$, $\hat{\varepsilon} = 2.659$) from rpm reductions ($N = 760$, $\hat{\varepsilon} = 2.803$) reveals no statistically significant asymmetry (difference $-0.144$, vessel CV3 $p = 0.250$).

\begin{table}[htbp]
\centering
\caption{Sensitivity of the discrete open-sea engine-order event estimator across definitions and placebo tests.}
\label{tab:B3}
\renewcommand{\arraystretch}{1.18}
\setlength{\tabcolsep}{3.8pt}
{\footnotesize
\begin{tabularx}{\textwidth}{>{\raggedright\arraybackslash}X >{\raggedleft\arraybackslash}p{1.1cm} >{\raggedleft\arraybackslash}p{0.9cm} >{\raggedleft\arraybackslash}p{1.6cm} >{\raggedleft\arraybackslash}p{1.1cm} >{\centering\arraybackslash}p{2.15cm} >{\raggedleft\arraybackslash}p{1.3cm}}
\toprule
\textbf{Event definition} & \textbf{Events ($N$)} & \textbf{Legs} & \textbf{Mean $\lvert\Delta r\rvert$ (\%)} & \textbf{Event $\hat{\varepsilon}$} & \textbf{WRE 95\% CI} & \textbf{First-stage $F$} \\
\midrule
Baseline (6 h apart, $\lvert\Delta r\rvert \ge 3\%$, steady) & 1,421 & 500 & 9.33 & 2.741 & [2.656, 2.860] & 4,112.4 \\
Lower step threshold ($\lvert\Delta r\rvert \ge 2\%$) & 2,087 & 606 & 7.07 & 2.737 & [2.639, 2.860] & 3,281.8 \\
Higher step threshold ($\lvert\Delta r\rvert \ge 5\%$) & 832 & 341 & 13.30 & 2.734 & [2.658, 2.827] & 6,322.6 \\
Wider gap (9 h apart) & 1,523 & 563 & 8.23 & 2.762 & [2.576, 2.924] & 1,101.3 \\
Wider gap (12 h apart) & 1,463 & 572 & 7.60 & 2.716 & [2.511, 2.963] & 645.7 \\
Without steadiness filter & 3,662 & 842 & 7.14 & 2.329 & [2.122, 2.494] & 881.8 \\
Single clean step (flat rpm 6 h before and after) & 766 & 353 & 8.90 & 2.742 & [2.657, 2.959] & 3,137.9 \\
Minimal weather change (below-median shifts) & 242 & 157 & 10.03 & 2.796 & [2.703, 2.866] & 4,611.1 \\
Speed-up events only ($\Delta r > 0$) & 661 & 353 & 5.62 (med.) & 2.659 & [2.513, 2.739] & --- \\
Slowdown events only ($\Delta r < 0$) & 760 & 388 & 5.83 (med.) & 2.803 & [2.663, 2.965] & --- \\
Placebo (steady pairs, $\lvert\Delta r\rvert < 0.5\%$) & 7,009 & 885 & 0.12 & 0.923 & [0.307, 1.884] & 15.5 \\
\bottomrule
\end{tabularx}
}
\vspace{3pt}
\parbox{\textwidth}{\scriptsize\raggedright \textit{Notes:} Baseline, raised, and lowered event definitions span 20 vessels; threshold 2\%, without-steadiness, and placebo span 21 vessels; threshold 5\% spans 19 vessels. WRE 95\% CIs are vessel-clustered.}
\end{table}

Table~\ref{tab:B4} reports the complete directional lead-lag regressions and within-leg metocean response regressions discussed in Section~\ref{sec:res_validity}. While a 1\% increase in engine rpm raises vessel speed by $+0.994\%$ within one hour, an unexplained 1\% speed shortfall elicits an rpm adjustment of only $+0.014\%$ over both the following hour and the following day, less than 2\% of the $+0.990\%$ rpm change required for full schedule recovery. Similarly, within voyage legs, higher waves and stronger head winds reduce speed over ground and raise fuel burn, but their effects on engine rpm are negligible in size ($+0.028\%$ per 1 m of wave height, with a confidence interval that includes zero, and $-0.019\%$ per 1 m/s of head wind, with one that does not), whereas a 1 m/s following current raises SOG by $+12.65\%$ while prompting only a slight $-0.63\%$ rpm reduction.

\begin{table}[htbp]
\centering
\caption{Directional lead-lag tests and within-leg weather response regressions.}
\label{tab:B4}
\renewcommand{\arraystretch}{1.18}
\setlength{\tabcolsep}{3.8pt}
{\footnotesize
\begin{tabularx}{\textwidth}{>{\raggedright\arraybackslash}p{2.8cm} >{\raggedright\arraybackslash}p{2.2cm} >{\raggedright\arraybackslash}X >{\raggedleft\arraybackslash}p{1.70cm} >{\centering\arraybackslash}p{2.4cm} >{\raggedleft\arraybackslash}p{1.3cm}}
\toprule
\textbf{Panel and test} & \textbf{Outcome} & \textbf{Regressor (unit)} & \textbf{Response (\%)} & \textbf{95\% CI} & \textbf{$N$} \\
\midrule
A. Lead-lag (10-min, T2) & $\Delta \log V$ & $\Delta \log r$, current + 6 lags (1\%) & $+0.994$ & [+0.934, +1.055] & 2,598,231 \\
A. Lead-lag (10-min, T1) & $\Delta \log r$ & $\Delta \log V$, 6 prior lags (1\%) & $-0.014$ & [-0.029, +0.001] & 2,598,231 \\
A. Lead-lag (daily, T3) & Next-day $\Delta \log r$ & Daily speed residual (1\%) & $-0.014$ & [-0.039, +0.010] & 16,978 \\
B. Within-leg weather & Engine rpm & Total wave height (1 m) & $+0.028$ & [-0.154, +0.221] & 157,471 \\
B. Within-leg weather & Engine rpm & Head-wave component (1 m) & $-0.073$ & [-0.169, +0.036] & 157,471 \\
B. Within-leg weather & Engine rpm & Head-wind component (1 m/s) & $-0.019$ & [-0.033, -0.003] & 157,471 \\
B. Within-leg weather & Engine rpm & Following current (1 m/s) & $-0.627$ & [-0.975, -0.293] & 157,471 \\
B. Within-leg weather & Speed over ground & Total wave height (1 m) & $-3.683$ & [-4.118, -3.231] & 157,471 \\
B. Within-leg weather & Speed over ground & Head-wave component (1 m) & $-1.825$ & [-1.996, -1.637] & 157,471 \\
B. Within-leg weather & Speed over ground & Following current (1 m/s) & $+12.655$ & [+11.422, +13.778] & 157,471 \\
B. Within-leg weather & Main-engine fuel & Total wave height (1 m) & $+1.986$ & [+1.456, +2.526] & 157,471 \\
\bottomrule
\end{tabularx}
}
\vspace{3pt}
\parbox{\textwidth}{\scriptsize\raggedright \textit{Notes:} Panel A reports vessel-clustered CR1 95\% CIs across 21 vessels. Full schedule recovery in T1 and T3 corresponds to $-0.990\%$. Panel B reports vessel-clustered WRE 95\% CIs with voyage-leg fixed effects.}
\end{table}

\subsection{Speed-band selection simulation and two-dataset synthetic ML diagnostic}
\label{app:b_sim}

Table~\ref{tab:B5} documents the speed-band regression check from Section~\ref{sec:res_hetero}. On the real operational panel, slicing observations by recorded SOG produces a collapsing slope of 0.622 below 10 kn that rises to 1.930 in the 12--14 kn band, mirroring prior noon-report studies. Running the exact same regression on 20 synthetic datasets generated with a strictly constant causal speed--fuel elasticity (holding empirical rpm and resistance residual distributions fixed) closely reproduces this pattern (0.501 below 10 kn rising to 1.892 in 12--14 kn). Because heavy-weather slowdowns concentrate disproportionately in the lowest recorded speed bin, conditioning on observed speed can create an apparent low-speed flattening even when true propulsion physics has zero curvature.

\begin{table}[htbp]
\centering
\caption{Piecewise speed-band OLS elasticities on observed data versus strictly constant-elasticity simulations.}
\label{tab:B5}
\renewcommand{\arraystretch}{1.18}
\setlength{\tabcolsep}{3.8pt}
{\footnotesize
\begin{tabularx}{\textwidth}{>{\raggedright\arraybackslash}p{2.3cm} >{\raggedleft\arraybackslash}p{1.65cm} >{\centering\arraybackslash}X >{\centering\arraybackslash}X >{\centering\arraybackslash}X}
\toprule
\textbf{Recorded SOG band} & \textbf{Sample share (\%)} & \textbf{Real data (all windows)} & \textbf{Real data (moderate seas)} & \textbf{Constant-elasticity simulation} \\
\midrule
Below 10 kn & 9.2 & 0.622 [0.491, 0.753] & 0.829 [0.568, 1.091] & 0.501 [0.495, 0.506] \\
10 to 12 kn & 45.5 & 1.342 [1.036, 1.648] & 1.445 [1.106, 1.783] & 1.432 [1.427, 1.437] \\
12 to 14 kn & 40.3 & 1.930 [1.704, 2.156] & 1.974 [1.751, 2.198] & 1.892 [1.888, 1.900] \\
Above 14 kn & 5.0 & 1.780 [1.555, 2.005] & 1.910 [1.673, 2.148] & 1.744 [1.729, 1.768] \\
\bottomrule
\end{tabularx}
}
\vspace{3pt}
\parbox{\textwidth}{\scriptsize\raggedright \textit{Notes:} Real-data columns report vessel-clustered CR1 95\% CIs. The simulation column reports the mean and 2.5th--97.5th percentile range across 20 Monte Carlo draws generated under a strictly constant speed--fuel elasticity.}
\end{table}

Finally, Table~\ref{tab:B6} reports the two-dataset synthetic diagnostic from Section~\ref{sec:res_ml} verifying that operational confounding, rather than LightGBM tree regularization, causes speed-only ML models to understate fuel changes on real engine-order events. When synthetic data are generated under a naive causal graph where observed speed directly drives fuel (World 1), Model A recovers 97.2\% of the true event fuel change across all step sizes (95.5\% even on small 3--5\% steps). Under the physical rpm-driven causal graph of Figure~\ref{fig:3}b (World 2), the identical LightGBM architecture drops to 64.5\% overall and 37.6\%--42.8\% on moderate 3--10\% steps, whereas Model C evaluated on real observed speed and rpm inputs recovers 92.5\% consistently across step sizes.

\begin{table}[htbp]
\centering
\caption{Two-dataset synthetic DGP diagnostic for Model A (speed-only) and Model C (speed plus rpm) across discrete event sizes.}
\label{tab:B6}
\renewcommand{\arraystretch}{1.18}
\setlength{\tabcolsep}{3.0pt}
{\scriptsize
\begin{tabularx}{\textwidth}{>{\raggedright\arraybackslash}p{3.25cm} >{\raggedright\arraybackslash}X >{\raggedleft\arraybackslash}p{0.95cm} >{\raggedleft\arraybackslash}p{1.0cm} >{\raggedleft\arraybackslash}p{1.3cm} >{\raggedleft\arraybackslash}p{1.3cm} >{\raggedleft\arraybackslash}p{1.3cm} >{\raggedleft\arraybackslash}p{1.3cm}}
\toprule
\textbf{Synthetic DGP world} & \textbf{Event step size} & \textbf{Events ($N$)} & \textbf{True $\varepsilon$} & \textbf{Model A pred. $\varepsilon$} & \textbf{Model A recovery (\%)} & \textbf{Model C pred. $\varepsilon$} & \textbf{Model C recovery (\%)} \\
\midrule
World 1 (Speed drives fuel) & All events & 1,421 & 2.566 & 2.494 & 97.2 & 2.648 & 103.2 \\
World 1 (Speed drives fuel) & 3\% to 5\% & 600 & 2.539 & 2.426 & 95.5 & 2.737 & 107.8 \\
World 1 (Speed drives fuel) & 5\% to 10\% & 390 & 2.624 & 2.420 & 92.2 & 2.670 & 101.7 \\
World 1 (Speed drives fuel) & 10\% to 20\% & 348 & 2.572 & 2.493 & 96.9 & 2.631 & 102.3 \\
World 1 (Speed drives fuel) & 20\% or more & 83 & 2.550 & 2.546 & 99.8 & 2.685 & 105.3 \\
World 2 (Rpm drives speed \& fuel) & All events & 1,421 & 2.726 & 1.759 & 64.5 & 2.522 & 92.5 \\
World 2 (Rpm drives speed \& fuel) & 3\% to 5\% & 600 & 2.850 & 1.070 & 37.6 & 2.690 & 94.4 \\
World 2 (Rpm drives speed \& fuel) & 5\% to 10\% & 390 & 2.937 & 1.258 & 42.8 & 2.710 & 92.3 \\
World 2 (Rpm drives speed \& fuel) & 10\% to 20\% & 348 & 2.593 & 1.755 & 67.7 & 2.581 & 99.5 \\
World 2 (Rpm drives speed \& fuel) & 20\% or more & 83 & 2.861 & 1.979 & 69.2 & 2.393 & 83.7 \\
\bottomrule
\end{tabularx}
}
\vspace{3pt}
\parbox{\textwidth}{\scriptsize\raggedright \textit{Notes:} Both synthetic worlds use the exact empirical covariate and event structure of the 21-vessel panel and identical LightGBM training hyperparameters (Table~\ref{tab:A2}). Model predictions are evaluated out of fold on the 1,421 open-sea engine-order events.}
\end{table}

\end{document}